%% file: main.tex
\documentclass[journal]{IEEEtran}
\input{package}
\newcommand{\ours}{\mbox{ConfluxNav}\xspace}
\providecommand{\citep}{\cite}

\title{ConfluxNav: Unifying RL Specialists via On-Policy Distillation\\for Generalist Embodied Navigation}
\author{%
  Aocheng~Luo\textsuperscript{1,2,$\ast$}\quad
  Shaoan~Wang\textsuperscript{1,2,$\ast$,\textdagger}\quad
  Shihan~Kong\textsuperscript{1}\quad
  Xiheng~Yu\textsuperscript{1}\quad
  Yifei~Wang\textsuperscript{1}\\[2.5pt]
  Xingyu~Chen\textsuperscript{3}\quad
  Dongyue~Li\textsuperscript{1}\quad
  Weixin~Wang\textsuperscript{2}\quad
  Tingxiang~Fan\textsuperscript{2,\textdaggerdbl}\quad
  Junzhi~Yu\textsuperscript{1,\textdaggerdbl}%
}
\hypersetup{
  pdftitle={ConfluxNav: Unifying RL Specialists via On-Policy Distillation for Generalist Embodied Navigation},
  pdfauthor={Aocheng Luo, Shaoan Wang, Shihan Kong, Xiheng Yu, Yifei Wang, Xingyu Chen, Dongyue Li, Weixin Wang, Tingxiang Fan, Junzhi Yu},
  pdfsubject={Embodied navigation},
  pdfkeywords={embodied navigation; vision-language-action model; reinforcement learning; on-policy distillation}
}

\makeatletter
\def\ps@preprint{%
  \let\@oddhead\@empty\let\@evenhead\@empty
  \def\@oddfoot{\hfil{\color{muted}\normalfont\footnotesize\thepage}\hfil}%
  \let\@evenfoot\@oddfoot}
\renewcommand{\maketitle}{%
  \thispagestyle{empty}%
  \vspace*{-42pt}%
  \noindent\makebox[\textwidth][r]{%
    \href{https://www.pku.edu.cn/}{\includegraphics[height=26pt]{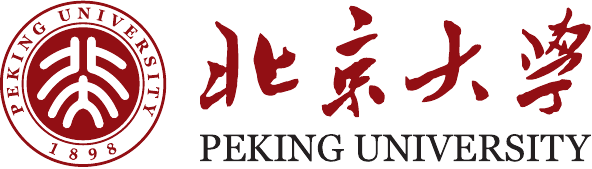}}%
    \hspace{12pt}\raisebox{4pt}{\color{rulegray}\rule{0.45pt}{18pt}}\hspace{12pt}%
    \href{https://www.lightorigins.com/}{\raisebox{5.25pt}{\includegraphics[height=15.5pt]{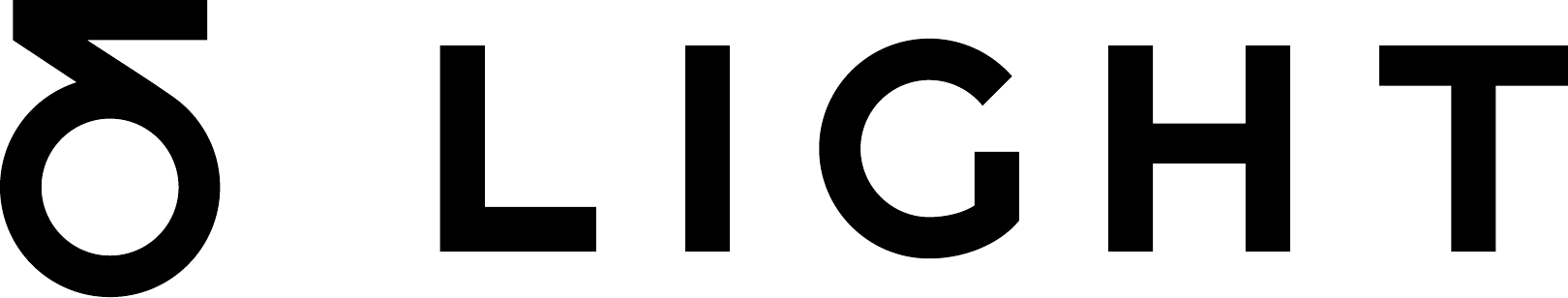}}}%
  }\par
  \vspace{7pt}{\color{rulegray}\hrule height 0.5pt}\vspace{11pt}%
  \begingroup
    \centering
    {\fontsize{18.4}{22}\selectfont\bfseries\color{ink}\@title\par}%
    \vspace{9pt}%
    {\fontsize{12}{14}\selectfont\@author\par}%
    \vspace{7pt}%
    {\fontsize{11}{13}\selectfont
      \textsuperscript{1}\,Peking University\qquad
      \textsuperscript{2}\,Light Origins\qquad
      \textsuperscript{3}\,Zhongguancun Academy\par}%
    \vspace{3pt}%
    {\small\color{muted}\textsuperscript{$\ast$}\,Equal contribution\qquad
      \textsuperscript{\textdagger}\,Project Leader\qquad
      \textsuperscript{\textdaggerdbl}\,Corresponding authors\par}%
    \vspace{4pt}%
    {\normalsize\color{ink}\textbf{Project Page:}\enspace
      \urlstyle{same}\url{https://luoac.github.io/ConfluxNav-web/}\par}%
  \endgroup
}
\makeatother
\renewenvironment{abstract}{%
  \begin{center}\large\bfseries Abstract\end{center}%
  \fontsize{10.5}{12.9}\selectfont\noindent\ignorespaces
}{\par}
\renewenvironment{IEEEkeywords}{%
  \medskip\noindent\fontsize{8.6}{10.5}\selectfont
  \textbf{Keywords}\enspace\ignorespaces
}{\par}

\begin{document}
\pagestyle{preprint}
\onecolumn
\bstctlcite{IEEEtran:BSTcontrol}
\maketitle
\vspace{8pt}
\input{section/overview}
\vspace{9pt}

\begin{abstract}
Online reinforcement learning (RL) has emerged as an effective approach to improving vision-and-language navigation beyond imitation learning. However, extending RL to multiple navigation tasks can undermine the performance of individual tasks. Empirically, a policy trained jointly on instruction following, object goal navigation and embodied visual tracking underperforms its single-task counterparts. To address this, we present \ours, a framework that decouples task specialization from policy unification. We first train a dedicated RL specialist for each task family and subsequently distill their expertise into a single generalist through multi-teacher on-policy distillation (MOPD). Each specialist provides supervision on trajectories generated by the student itself. Across three representative benchmarks (R2R, MP3D, and EVT-Bench DT), RL lifts mean success rate from 63.3\% under supervised fine-tuning to 76.0\% for the specialists, and the 4B generalist retains 75.8\%, 1.6 points above multi-task RL. With panoramic RGB input, it achieves state-of-the-art success rates on eight of ten public benchmarks. The 2B and 0.8B students gain 13.6 and 11.7 points over supervised fine-tuning and 1.1 and 3.1 points over multi-task RL. Real-world experiments demonstrate transfer across quadruped and humanoid robots. These results highlight specialization followed by distillation as an effective strategy for learning generalist navigation policies across model scales.
\end{abstract}


\twocolumn
\input{section/intro}
\input{section/related_work}
\input{section/method}
\input{section/post_training}
\input{section/experiments}
\input{section/conclusion}
\FloatBarrier
\input{section/appendix}
\FloatBarrier

\bibliographystyle{IEEEtran}
\bibliography{references}
\end{document}

%% file: package.tex
\usepackage{amsmath,amssymb,dsfont}

\DeclareSymbolFont{timesdigits}{OT1}{ptm}{m}{n}
\SetSymbolFont{timesdigits}{bold}{OT1}{ptm}{b}{n}
\DeclareMathSymbol{0}{\mathalpha}{timesdigits}{`0}
\DeclareMathSymbol{1}{\mathalpha}{timesdigits}{`1}
\DeclareMathSymbol{2}{\mathalpha}{timesdigits}{`2}
\DeclareMathSymbol{3}{\mathalpha}{timesdigits}{`3}
\DeclareMathSymbol{4}{\mathalpha}{timesdigits}{`4}
\DeclareMathSymbol{5}{\mathalpha}{timesdigits}{`5}
\DeclareMathSymbol{6}{\mathalpha}{timesdigits}{`6}
\DeclareMathSymbol{7}{\mathalpha}{timesdigits}{`7}
\DeclareMathSymbol{8}{\mathalpha}{timesdigits}{`8}
\DeclareMathSymbol{9}{\mathalpha}{timesdigits}{`9}
\SetMathAlphabet{\mathrm}{normal}{OT1}{ptm}{m}{n}
\SetMathAlphabet{\mathrm}{bold}{OT1}{ptm}{b}{n}

\usepackage[table]{xcolor}
\usepackage{graphicx}
\usepackage{stfloats,placeins}
\usepackage{booktabs,multirow}

\usepackage{enumitem}
\usepackage{xspace,url,cite}
\usepackage{algorithm,algpseudocode}
\usepackage[font=footnotesize]{caption}
\definecolor{ink}{HTML}{1B2128}
\definecolor{muted}{HTML}{454D56}
\definecolor{rulegray}{HTML}{AFB6BC}
\definecolor{linkblue}{HTML}{155D85}
\usepackage[breaklinks=true,colorlinks=true,allcolors=linkblue,bookmarks=true]{hyperref}

%% file: section/overview.tex
\noindent\begin{minipage}{\textwidth}
    \captionsetup{type=figure}
    \centering
    \includegraphics[width=\textwidth]{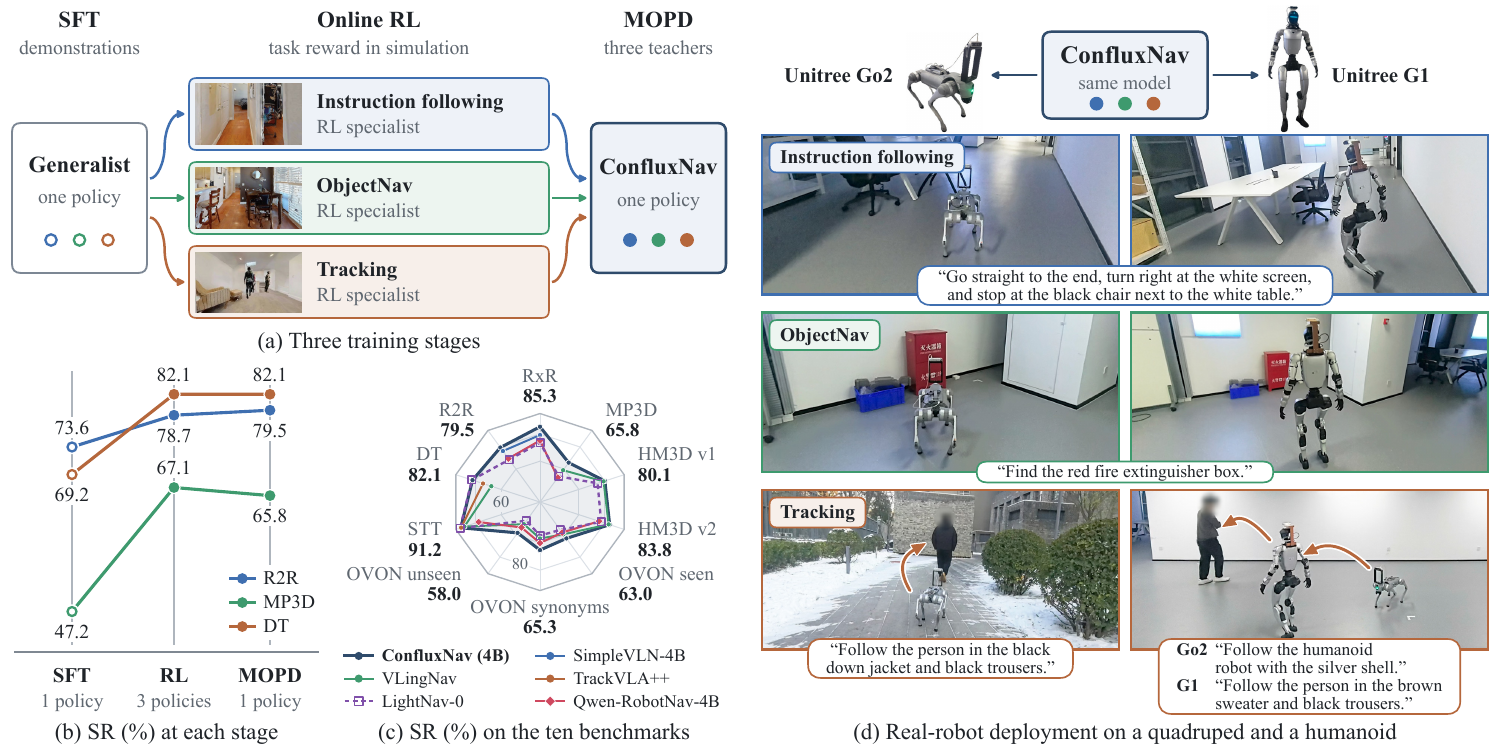}
    \caption{\textbf{\ours at a glance.} (a) Supervised fine-tuning (SFT) yields one generalist policy for instruction following, ObjectNav, and embodied visual tracking. Online reinforcement learning (RL) turns it into one specialist per task family, and multi-teacher on-policy distillation (MOPD) unifies the three specialists in one policy. (b) Success rate (SR) at each stage on R2R~\citep{anderson2018vision}, MP3D~\citep{chang2017matterport3d}, and distracted tracking (DT)~\citep{wang2025trackvla} with a panoramic camera. (c) SR across ten benchmarks. Numbers show the SR of \ours (4B) with panoramic input. LightNav-0~\citep{wang2026lightnav}, SimpleVLN-4B~\citep{hong2026simplevln}, and VLingNav~\citep{wang2026vlingnav} use monocular input. Qwen-RobotNav-4B~\citep{zhang2026qwenrobotnav} uses multiple views except on STT, where it uses a single view. TrackVLA++~\citep{liu2025trackvla++} uses four views. Gaps indicate unreported results. (d) Real-robot runs of the same model on a Unitree Go2 quadruped (left column) and a Unitree G1 humanoid (right column). In each of the first two rows, both robots receive the instruction printed below the photos. In the last row, the instruction of each robot is printed below its photo, and each arrow points from a robot to the person or the robot that it follows.}
    \label{fig:teaser}
\end{minipage}\par

%% file: section/intro.tex
\section{Introduction}

\IEEEPARstart{R}{ecent} advances in vision-language models (VLMs) have substantially improved the ability of embodied agents to interpret natural language instructions and ground them in complex visual environments~\citep{zhang2024navid,zhang2024uni,wei2025streamvln}. By leveraging the visual and linguistic knowledge acquired through large-scale pretraining, VLM-based navigation policies have demonstrated promising generalization to unseen environments, novel objects, and diverse navigation instructions~\citep{zhang2025embodied,chu2026abotn0,gong2026abotn1,zhang2026qwenrobotnav}. Most existing approaches rely on imitation learning, where pretrained VLMs are fine-tuned to reproduce expert actions from offline demonstrations. Despite its effectiveness, imitation learning provides limited supervision on the long-term consequences of individual decisions and remains susceptible to the distribution shift induced by compounding errors during deployment~\citep{ross2011dagger}.

Online reinforcement learning (RL) has emerged as a promising approach to overcoming these limitations in vision-and-language navigation (VLN)~\citep{anderson2018vision}. Through interaction with simulated environments, agents learn from the outcomes of their own decisions, allowing them to explore alternative strategies and recover from accumulated errors. Recent studies have demonstrated that RL post-training can substantially improve VLM-based navigation policies beyond imitation learning~\citep{qi2025vln,gao2025octonav}.

Extending these benefits to generalist navigation policies, however, remains challenging. Embodied navigation encompasses diverse tasks, including instruction following~\citep{anderson2018vision}, object goal navigation (ObjectNav)~\citep{yokoyama2024hm3d}, and embodied visual tracking (EVT)~\citep{wang2025trackvla}. While these tasks share fundamental capabilities such as visual grounding and spatial reasoning, they differ considerably in their objectives and reward structures. Jointly optimizing these heterogeneous objectives through multi-task RL can introduce gradient conflicts, where updates benefiting one task compromise performance on others~\citep{yu2020gradient}.

We empirically observe negative transfer in all three task families. Starting from the same supervised initialization, the jointly trained policy underperforms its independently trained counterparts on each representative benchmark. This observation raises a central question: \emph{Can a single generalist retain the performance of independently optimized RL specialists?}

To address this question, we present \ours, a framework that decouples task specialization from policy unification (Fig.~\ref{fig:teaser}). Starting from a shared policy obtained through supervised fine-tuning (SFT), we independently train a specialist for each task family using group relative policy optimization (GRPO)~\citep{shao2024deepseekmath} with task-specific terminal rewards. This allows each specialist to develop its own navigation strategies without interference from other task objectives.

We subsequently consolidate these specialists into a single generalist through multi-teacher on-policy distillation (MOPD)~\citep{agarwal2024gkd,ma2026mopd}. Conventional offline distillation relies on expert-generated trajectories~\citep{rusu2016policy,xu2025rldg} and remains susceptible to distribution shift during deployment. In contrast, MOPD allows the student to interact with the environment under its own policy while receiving token-level supervision from the corresponding specialist. The student thus acquires task-specific behaviors under its own state distribution without jointly optimizing heterogeneous reward functions. The same specialists can also transfer their capabilities to smaller students through this distillation process.

To support both RL and on-policy distillation, \ours{} adopts a unified token representation for visual grounding and continuous trajectory prediction. Existing navigation policies typically trade motion precision for the ease of likelihood computation by generating discrete action commands~\citep{zhang2024navid,wei2025streamvln} or require separate continuous action heads~\citep{wang2025trackvla,zhang2026qwenrobotnav}. \ours{} predicts an affordance point and an object point, followed by three residual vector quantization (RVQ) tokens that decode into a continuous trajectory. This representation provides exact token log-probabilities, allowing SFT, RL, and distillation to operate on the same action space.

Our main contributions are summarized as follows:
\begin{enumerate}[label=\arabic*), leftmargin=*, labelindent=0.5em, itemsep=1pt, topsep=2pt]
    \item \textbf{Specialization and unification for generalist navigation.} We observe negative transfer in multi-task RL across three task families and present \ours, which unifies independently optimized RL specialists through multi-teacher on-policy distillation. The student learns from every specialist without a joint reward.
    \item \textbf{A unified action representation for navigation post-training.} We introduce a token-based representation that combines visual grounding and continuous trajectory prediction, providing a common probabilistic action interface for imitation learning, RL, and distillation. The same tokens are shared across cameras and model sizes.
    \item \textbf{Generalist navigation across tasks, model scales, and embodiments.} \ours{} achieves state-of-the-art success rates on eight of ten public benchmarks with panoramic RGB input. Across three representative benchmarks, our 4B, 2B, and 0.8B students improve mean success rate over their SFT policies by 12.5, 13.6, and 11.7 percentage points and over their multi-task RL counterparts by 1.6, 1.1, and 3.1 points. Real-world experiments further demonstrate transfer across quadruped and humanoid robots.
\end{enumerate}

%% file: section/related_work.tex
\section{Related Work}
\label{sec:related_work}

\subsection{Generalist Embodied Navigation}

Instruction following~\citep{anderson2018vision,ku2020room,Krantz2020BeyondTN}, ObjectNav~\citep{yokoyama2024hm3d}, and embodied visual tracking~\citep{wang2025trackvla} were long treated as separate problems, solved by chains of perception, mapping, and planning modules~\citep{yokoyama2024vlfm,cao2024cognav} or by task-specific end-to-end policies. Video VLMs have replaced both with one backbone. NaVid~\citep{zhang2024navid} predicts navigation actions from monocular RGB video, later models add tasks and streaming memory~\citep{zhang2024uni,wei2025streamvln}, and navigation foundation models train one backbone across tasks, environments, and embodiments~\citep{zhang2025embodied,chu2026abotn0,gong2026abotn1,zhang2026qwenrobotnav}.

Recent task-specific systems have strengthened perception and planning. For instruction following, they add implicit semantic and geometric memories~\citep{zeng2026janusvln}, a learned bird's-eye map~\citep{lian2026mapdream}, or a split into global path planning and local target localization~\citep{xin2026agentvln}. For ObjectNav, modular systems organize exploration around frontiers, objects, and rooms and combine semantic with geometric evidence~\citep{zhang2025apexnav,zhu2026strive,zhu2026sysnav,padilla2026openfrontier}, while learned policies add instruction following~\citep{xue2026omninav}. For tracking, they preserve the target's identity with reasoning and memory~\citep{liu2025trackvla++}. Their sensor and control interfaces differ, and none provides a shared post-training interface for the three task families.

Several policies produce an explicit trace before each action. VLingNav~\citep{wang2026vlingnav} triggers textual reasoning only when it is needed, and DualVLN~\citep{wei2025dualvln} grounds a pixel goal with a slow planner and passes it to a fast trajectory policy. \ours instead emits a short pointing prefix before its action tokens, with a bounded decoding cost and no separate planner.

\subsection{Reinforcement Learning for Navigation Policies}

RL has long complemented imitation in embodied navigation. Large-scale on-policy RL trains task-specific navigators~\citep{zeng2024poliformer}, and RL fine-tuning improves policies pretrained by imitation~\citep{ramrakhya2023pirlnav}, including a large multi-task transformer policy~\citep{hu2025flare}. These policies act over a few discrete primitives, so action probabilities are available and rollouts are cheap.

For VLM-based policies, the common approach is RL with verifiable rewards. GRPO~\citep{shao2024deepseekmath,guo2025deepseek} replaces the learned critic with rewards standardized within a group of samples for the same input. VLN-R1~\citep{qi2025vln} and OctoNav~\citep{gao2025octonav} apply it to policies that predict discrete commands, and ActiveVLN~\citep{zhang2025activevln} trains on whole multi-turn closed-loop rollouts. ABot-N1~\citep{gong2026abotn1} applies format, target, and safety rewards to the joint chain-of-thought and pixel-goal output of its slow system. Robostral Navigate~\citep{bounhar2026robostral} rewards the final distance to the goal and restricts its rollout pool to the tasks that its supervised policy fails. SimpleVLN~\citep{hong2026simplevln}, a recent preprint, combines SFT, dataset aggregation (DAgger)~\citep{ross2011dagger}, and RL. However, these methods optimize discrete motion commands or image-plane goals, in some cases after a reasoning trace, rather than a trajectory.

Whether RL can optimize a trajectory directly depends on the action interface. Discrete commands decoded as language tokens~\citep{zhang2024navid,wei2025streamvln} have exact probabilities but quantize motion coarsely, and quantized action tokens keep generation inside the model but trade precision for a short output~\citep{kim2024openvla,qu2025spatialvla}. Diffusion, flow-matching, and regression heads produce continuous actions but generate them outside the language model~\citep{wang2025trackvla,zhang2026qwenrobotnav}, where no token log-probabilities are available. RL methods for flow-based policies therefore recast the denoising process as a Markov decision process~\citep{chen2025pi_,zhang2025reinflow}, whereas autoregressive vision-language-action (VLA) policies improve with outcome rewards alone~\citep{li2025simplevla}. Each decision of \ours is a short token sequence with an exact log-probability that still decodes to continuous waypoints, since residual quantization recovers the precision of the action without an extra action head.

\subsection{On-Policy and Multi-Teacher Distillation}

On-policy distillation (OPD) trains a student toward the output distribution of a teacher on sequences that the student samples itself, which removes the mismatch between training on teacher outputs and generating from the student. MiniLLM~\citep{gu2024minillm} minimizes the reverse Kullback--Leibler (KL) divergence to the teacher with a policy-gradient method, and GKD~\citep{agarwal2024gkd} generalizes the divergence. MiMo-V2-Flash~\citep{xiaomi2026mimov2flash} and MOPD~\citep{ma2026mopd} extend OPD to several teachers, which are trained per domain, mainly by RL, and each student rollout is routed to the teacher of its domain.

In sequential decision making, training one policy on several tasks with RL can suffer from interference between the tasks, since their gradients may conflict and their returns differ in scale~\citep{yu2020gradient,hessel2019popart}. Policy distillation~\citep{rusu2016policy} avoids the joint objective by merging several task-specific RL teachers into one multi-task student. For VLA policies, RLDG~\citep{xu2025rldg} fine-tunes a generalist on data generated by task-specific RL policies, and VLA-OPD~\citep{zhong2026vla} distills one RL-fine-tuned VLA into a student on the student's own rollouts in manipulation. In navigation, MM-Nav~\citep{xu2025mm} distills three capability-specific RL experts into one VLA, first by offline imitation and then by DAgger-style teacher-student iteration.

In embodied navigation, however, the student's samples are closed-loop episodes of up to hundreds of decisions, so a teacher must score states that it may never reach itself, and the choice of the decisions that enter an update matters as in RL. As in MOPD, \ours routes each instance to the teacher of its task family, and it trains the student on its own rollouts with a clipped per-token reverse-KL objective and no task reward. Unlike RLDG and the offline stage of MM-Nav, the student is never trained on teacher rollouts, and unlike VLA-OPD, it learns from several teachers. The DAgger-style stage of MM-Nav also labels the student's own states, but with velocity targets for regression, whereas each teacher here scores the tokens that the student samples.

%% file: section/method.tex
\section{Model and Supervised Fine-Tuning}
\label{sec:model}

\begin{figure}[!t]
    \centering
    \includegraphics[width=\columnwidth]{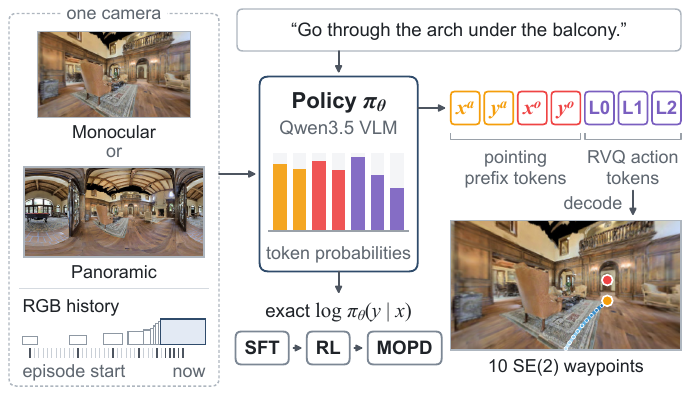}
    \caption{\textbf{Model of \ours.} The instruction and the RGB history of one camera, monocular or panoramic, enter a pretrained VLM with unchanged architecture. The history keeps recent frames densely and older frames sparsely and at lower resolution, as the schematic strip indicates. At each decision the model emits the seven tokens of Eq.~\eqref{eq:navigation-token-sequence}: the image coordinates $x^{a},y^{a}$ of an affordance point and $x^{o},y^{o}$ of an object point, and three RVQ action tokens (L0 to L2) that decode to 10 future $\mathrm{SE}(2)$ waypoints. The same tokens serve the three task families and are the actions that RL and MOPD train.}
    \label{fig:model-architecture}
\end{figure}

\subsection{Architecture Overview}

\ours is built on Qwen3.5-4B~\citep{qwen2026qwen35} and casts instruction following, ObjectNav, and embodied visual tracking as conditional token generation. At decision step $t$, the model receives a prompt with the natural-language instruction $\mathcal{I}$ and the egocentric RGB history $\mathcal{O}_{1:t}=\{\mathbf{o}_1,\ldots,\mathbf{o}_t\}$ of one camera and emits the response
\begin{equation}
    \begin{split}
        \mathbf{y}_t=\big[&\langle x^{a}\rangle,\langle y^{a}\rangle,\langle x^{o}\rangle,\langle y^{o}\rangle,\\
        &\langle\mathrm{act\_L0}_{k_0}\rangle,\langle\mathrm{act\_L1}_{k_1}\rangle,\langle\mathrm{act\_L2}_{k_2}\rangle\big].
    \end{split}
    \label{eq:navigation-token-sequence}
\end{equation}
The first four tokens form the dual-channel pointing prefix, which gives the image coordinates $(x^{a},y^{a})$ of an affordance point and $(x^{o},y^{o})$ of an object point in the current view, each quantized to 100 bins. The next three tokens carry the RVQ code indices $k_0,k_1,k_2$ of an action chunk, which decodes to 10 future $\mathrm{SE}(2)$ waypoints in the body frame of the robot, spaced $0.1\,$s apart, a geometric interface that does not depend on the low-level controller. The instruction alone specifies the task.

We keep the original architecture of Qwen3.5-4B and only add tokens to its vocabulary, namely the tokens of the pointing prefix and 256 action tokens for each of the three RVQ levels, so that all tokens are predicted by the original language-model head. The new embeddings are initialized from a zero-mean Gaussian with a standard deviation of $0.02$, and SFT trains all parameters, including the vision encoder. Each decision is a separate single-turn query, whose prompt is rebuilt from the history as it is resampled at that step and ends with the empty reasoning block of the chat template, so that the response starts with the pointing prefix. The 2B and 0.8B policies use the same pointing and action-token interface.

Because the response is generated autoregressively by the language-model head, the policy factorizes over its tokens,
\begin{equation}
    p_\theta(\mathbf{y}_t\mid\mathbf{x}_t)=\prod_{j=1}^{|\mathbf{y}_t|}p_\theta\big(y_{t,j}\mid\mathbf{x}_t,y_{t,<j}\big),
    \label{eq:token-factorization}
\end{equation}
where $\mathbf{x}_t$ is the input context of decision $t$ and $y_{t,j}$ is the $j$-th token of $\mathbf{y}_t$. Each factor is a softmax over the full vocabulary, so the exact log-probability of a response is a sum of at most seven terms from one forward pass. SFT maximizes it on expert responses, RL weights it by an advantage, and OPD compares its terms between the student and a teacher on the tokens that the student sampled. None of the three stages needs a surrogate likelihood or an additional action head.

\subsection{Visual Input and History Compression}
\label{sec:camera}\label{sec:history}

The RGB stream of an episode comes from one camera, either monocular (a single camera with a rectilinear lens) or panoramic (an equirectangular panorama). Since robots carry different cameras at different heights and pitches, SFT trains one policy with randomized cameras. Sources whose scenes can be replayed are rendered again along each expert trajectory with both cameras, and each episode draws its mounting height uniformly in $[0.25,1.7]\,$m and its pitch from a triangular distribution on $[-30^\circ,5^\circ]$.

Navigation needs recent geometric detail as well as long-horizon context, but encoding every past frame at native resolution makes the number of visual tokens grow with episode length. We therefore allocate visual tokens by recency, in the qualitative form of the Ebbinghaus forgetting curve~\citep{ebbinghaus2013image}. The history keeps a few anchor frames from the start of the episode and groups the other past frames into tiers by age. Frame sampling keeps recent frames densely and an increasingly sparse subset of older ones, and token pooling reduces the visual tokens of older frames by larger factors, while the newest frames keep their full resolution (Fig.~\ref{fig:model-architecture}). 

\subsection{Dual-Channel Pointing Prefix}
\label{subsec:pointing}

Before it emits an action, the model marks two points in the current view: the affordance point indicates where the agent can move next, and the object point localizes the task goal, either a target object or a goal location. Recent VLMs can express grounded decisions as image-plane points~\citep{yuan2024robopoint}, and the prefix is intended to let navigation training build on this ability. A pixel $(u,v)$ of a frame of $W\times H$ pixels is written as $x=\lfloor100\,u/W\rfloor$ and $y=\lfloor100\,v/H\rfloor$, and each index in $\{0,\ldots,99\}$ is one coordinate token shared by both axes and both points. Since the affordance point always precedes the object point, no channel-marker token is needed. Because the coordinates are normalized by the frame itself, the same tokens serve both cameras, and in a panorama they read as azimuth and elevation. As decoding is causal, the action tokens are conditioned on the predicted points, i.e., the model commits to an image-plane target before it emits motion. Both points are labeled automatically from simulator geometry, with the affordance label being the farthest point of the upcoming expert path that is visible in the current view and the object label the projected center of the 3D bounding box of the goal when the goal is visible. When the goal is not visible, the model emits the special token $\langle\mathrm{novis}\rangle$ after the affordance point in place of the object point.

\subsection{RVQ Action Tokenizer}
\label{sec:rvq}

A language-model head predicts tokens from a finite vocabulary. However, a single vocabulary of whole trajectories trades motion precision against vocabulary size, whereas a continuous action head would not provide the token log-probabilities that post-training uses. We therefore tokenize each action chunk with RVQ~\citep{zeghidour2022soundstream}, a coarse code followed by two residual refinements (Fig.~\ref{fig:model-architecture}).

Let $\boldsymbol{\tau}_t\in\mathbb{R}^{10\times3}$ stack the 10 $\mathrm{SE}(2)$ increments $(\Delta x_i,\Delta y_i,\Delta\theta_i)$ of the action chunk at step $t$, whose integration gives the 10 waypoints. The encoder $E$ normalizes and flattens the chunk and scales each increment by a Jacobian weight computed in the integrated trajectory space, which balances translation and heading errors, and gives $\mathbf{z}_t=E(\boldsymbol{\tau}_t)\in\mathbb{R}^{30}$. Three codebooks $\mathcal{C}_0,\mathcal{C}_1,\mathcal{C}_2$ of 256 codewords each then quantize $\mathbf{z}_t$ one level at a time. Starting from $\mathbf{r}_0=\mathbf{z}_t$, level $\ell\in\{0,1,2\}$ selects the codeword $\mathbf{q}_\ell=\mathcal{C}_\ell[k_\ell]$ and passes the residual to the next level:
\begin{equation}
    k_{\ell}=\arg\min_{k}\,d_J\big(\mathbf{r}_\ell,\mathcal{C}_\ell[k]\big),\qquad
    \mathbf{r}_{\ell+1}=\mathbf{r}_\ell-\mathbf{q}_\ell,
    \label{eq:rvq-residual}
\end{equation}
where $d_J$ is the Euclidean distance between two Jacobian-weighted vectors, under which the codebooks are fitted by residual $k$-means clustering of the action chunks in the SFT training data. Because $d_J$ only linearizes the trajectory error, the codes that label a training chunk are instead chosen to minimize the trajectory-level distance between the chunk $\boldsymbol{\tau}$ and its reconstruction $\hat{\boldsymbol{\tau}}$,
\begin{equation}
    d_{\mathrm{traj}}(\boldsymbol{\tau},\hat{\boldsymbol{\tau}})=\operatorname{ADE}(\boldsymbol{\tau},\hat{\boldsymbol{\tau}})+\lambda\,\big|\Theta(\boldsymbol{\tau})-\Theta(\hat{\boldsymbol{\tau}})\big|,
    \label{eq:trajectory-distance}
\end{equation}
where the average displacement error (ADE) compares the integrated waypoints of two chunks, $\Theta(\boldsymbol{\tau})=\sum_{i}\Delta\theta_i$ is the accumulated heading change of a chunk, and $\lambda=0.3$. The indices $k_0,k_1,k_2$ are emitted as the level-specific action tokens of Eq.~\eqref{eq:navigation-token-sequence}, and a reserved combination of the three codes, which decodes to zero motion, represents a stop.

For a generated prefix of $L$ action tokens, the chunk is reconstructed from the sum of the selected codewords,
\begin{equation}
    \tilde{\boldsymbol{\tau}}_t^{(L)}=E^{-1}\Big(\sum_{\ell=0}^{L-1}\mathbf{q}_\ell\Big),\qquad L\in\{1,2,3\},
    \label{eq:rvq-prefix-decoding}
\end{equation}
where the decoder $E^{-1}$ undoes the weighting and the normalization and reshapes the sum into 10 increments, which are integrated in $\mathrm{SE}(2)$ to recover 10 waypoints. Every non-empty prefix therefore yields an executable trajectory, while full three-level decoding, which all our experiments use, gives the finest one, and the three tokens together can represent $256^3$ different trajectories.

\subsection{Supervised Fine-Tuning}
\label{sec:sft}

SFT uses one mixture of navigation and visual question answering (VQA) data, with 10.2M instruction-following, 4.8M ObjectNav, and 2.9M tracking samples and 5.2M VQA samples. Instruction following draws on R2R and RxR together with ScaleVLN~\citep{wang2023scalevln} and SRDF~\citep{wang2024srdf}. ObjectNav draws on PIRLNav~\citep{ramrakhya2023pirlnav}, HM3D~\citep{ramakrishnan2021hm3d}, MP3D, VLNVerse~\citep{lin2025vlnverse}, Habitat-GS~\citep{xia2026habitatgs}, InteriorGS~\citep{miao2026towards}, our own exploration trajectories in HM3D-OVON and MP3D, and states collected with DAgger. Tracking draws on the person-following trajectories of EVT-Bench. Each navigation sample draws its camera and its mounting pose, with about 60\% of the samples using a monocular camera, 20\% a panorama, and 20\% a wide-angle lens that serves only as a training augmentation. The VQA samples come from 49 sources on spatial reasoning, pointing and grounding, affordance and trajectory prediction, and robot reasoning, and they are included to preserve the perception and reasoning abilities of the backbone.

SFT trains the backbone to predict the pointing and action tokens, and navigation and VQA samples share the causal language-model objective. Let $\mathcal{M}$ be the set of supervised response positions of a packed sequence and $\mathcal{W}\subset\mathcal{M}$ the positions of the pointing and action tokens. With the token loss $\ell_j=-\log p_{\theta}(y_j\mid\mathbf{x},y_{<j})$, we minimize
\begin{equation}
    \mathcal{L}_{\mathrm{SFT}}(\theta)=\frac{w\sum_{j\in\mathcal{W}}\ell_j+\sum_{j\in\mathcal{M}\setminus\mathcal{W}}\ell_j}{w\,|\mathcal{W}|+|\mathcal{M}\setminus\mathcal{W}|},
    \label{eq:sft-loss}
\end{equation}
where $p_\theta$ is the next-token distribution of the model and $y_j$ is the target token at position $j$. The weight $w=3$ keeps the few decision tokens from being outweighed by the other supervised tokens. For navigation samples, $\mathcal{M}$ covers the response tokens of Eq.~\eqref{eq:navigation-token-sequence}, which all belong to $\mathcal{W}$, whereas the answer tokens of a VQA sample all belong to $\mathcal{M}\setminus\mathcal{W}$. The supervised policy of our results is the SFT checkpoint with the best overall performance, and it initializes the three specialists.

%% file: section/post_training.tex
\section{Post-Training}
\label{sec:post-training}

Post-training proceeds in two stages, which sample task instances from the same training sets. Online RL first
trains one specialist per task family, starting from the supervised policy. Multi-teacher OPD then merges the three
RL specialists into a single distilled student.

\subsection{Training-Set Construction}
\label{sec:rl-data}

Both stages draw task instances from the original training splits of R2R and RxR
for instruction following, HM3D v1, MP3D, and HM3D-OVON for ObjectNav, and EVT-Bench
DT for tracking. Online RL learns only from groups of rollouts whose returns differ, since
the group-relative advantage of Eq.~\eqref{eq:grpo-advantage} vanishes when all
returns of a group are equal. Instances that the supervised policy already solves in most rollouts mostly yield all-success groups, which carry almost no contrast. We therefore run a census before training, in which the SFT policy reported in
Tabs.~\ref{tab:vln-ce}--\ref{tab:evt-bench} rolls out every navigation instance under the evaluation settings, with sampling at a
temperature of one in place of greedy decoding, and we retain the instances whose success rate
does not exceed 50\%. Unsolved instances
are kept, because the graded failure terms of Sec.~\ref{sec:rl-rewards} still rank the
episodes of an all-failure group.

HM3D-OVON needs an additional filter, because an OVON episode succeeds only at the objects listed as goals, but in many scenes the dataset leaves further objects of the goal category unlisted. Since a stop beside such an object is scored as a failure, the terminal reward would penalize a correct stop. An unsolved OVON instance may thus reflect an incomplete goal annotation rather than a hard task, so for OVON we discard the unsolved instances as well and retain only those with a nonzero success rate of at most 50\%.

\subsection{Online Reinforcement Learning}
\label{sec:online-rl}

\begin{figure*}[!t]
    \centering
    \includegraphics[width=\textwidth]{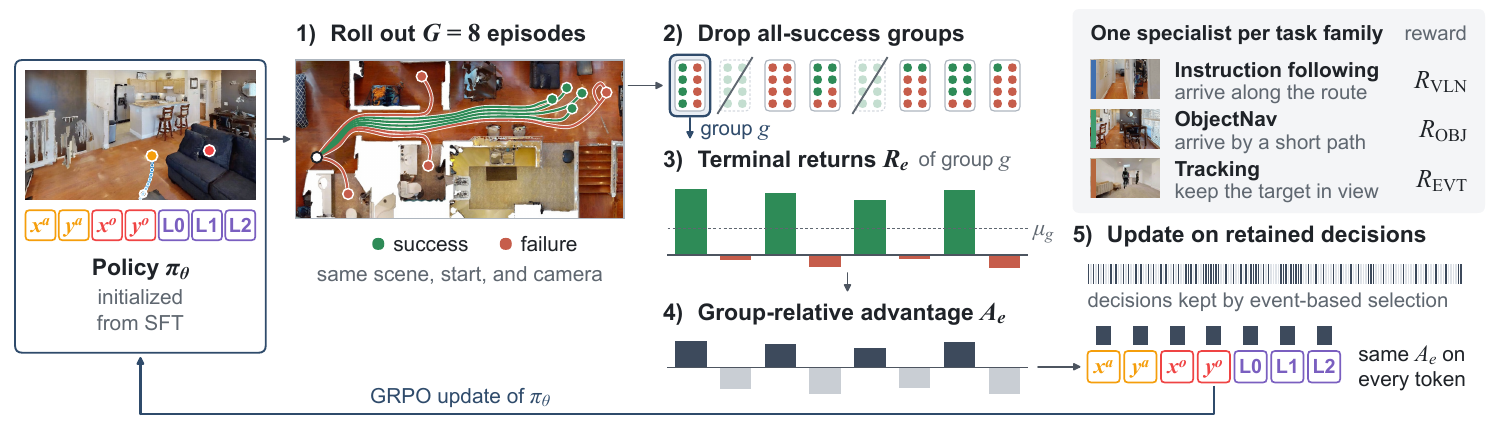}
    \caption{\textbf{Online RL with one specialist per task family.} Starting from the supervised policy, each update 1) samples $48$ task instances and rolls out $G=8$ episodes per instance, 2) discards all-success groups and keeps up to $32$ remaining groups, 3) scores the remaining episodes with the terminal return of the task family, 4) standardizes the returns within each group (Eq.~\eqref{eq:grpo-advantage}), and 5) applies the advantage $A_e$ to every token of the decisions retained by the event-based selector. Steps 3 and 4 show the eight episodes of the group $g$ of step 1, framed in step 2. }
    \label{fig:rl-pipeline}
\end{figure*}

Even with the DAgger samples, SFT remains token-level imitation. Since its loss does not reflect the consequences of a decision, it cannot single out the few decisions that determine the outcome of a
long episode, such as when to leave a dead end or where to stop. We therefore
post-train the supervised policy with online RL in simulation
(Fig.~\ref{fig:rl-pipeline}). All task families use the same token interface and rollout pipeline and select training decisions around events, but differ in the reward, the termination rules, and the execution of the trajectory.

\subsubsection{Problem Formulation}
\label{sec:rl-formulation}

A task instance $\xi$ specifies a scene, a start pose, an instruction
$\mathcal{I}$, a goal set, and a camera. Each instance draws a panoramic or a
monocular camera with equal probability and a mounting pose, and the rollouts
of a group share both, so that the comparison within a group is not confounded by the camera. Navigation is partially observable, since the policy receives neither depth
nor pose. At decision $t$, the policy conditions on the input context of
Eq.~\eqref{eq:token-factorization},
$\mathbf{x}_t=\operatorname{Prompt}(\mathcal{I},\Phi(\mathcal{O}_{1:t}))$, where $\Phi$ is the visual history compression. The policy
$\pi_\theta(\cdot\mid\mathbf{x}_t)$ generates, one token at a time, the tokens of the
response $\mathbf{y}_t$ of Eq.~\eqref{eq:navigation-token-sequence}.

Rollouts execute the decoded trajectory in the same way as the evaluation, so that RL adapts the policy to the execution under which it is tested. During training, an instruction-following or ObjectNav
episode ends when the policy emits a stop, when it exhausts a budget of environment
steps, or when the pose has barely moved over the last $20$ environment steps
(stuck truncation). 

An episode $e$ consists of $T_e$ decisions and receives a single terminal return
$R_e$ without discounting. The objective is
\begin{equation}
    \max_\theta\ \mathbb{E}_{\xi\sim\mathcal{D},\,e\sim\pi_\theta}\big[R_e\big],
    \label{eq:rl-objective}
\end{equation}
where $\mathcal{D}$ is the training distribution and
$\pi_\theta$ is initialized with the parameters $\theta_0$ of the supervised policy.
We use no KL penalty toward $\theta_0$, so training needs no reference model.

\subsubsection{Dynamic Sampling of Rollout Groups}
\label{sec:rl-sampling}

Each specialist samples $48$ instances without replacement per update, namely $24$ each from R2R and RxR for instruction following, $8$, $24$, and $16$
from HM3D v1, MP3D, and HM3D-OVON for ObjectNav, and all $48$ from EVT-Bench DT
for tracking. Each instance yields a group of $G=8$ rollouts with the same
scene and camera. A group in which all eight episodes succeed carries almost no contrast and is discarded. The update uses the first $32$ remaining groups, or all of them if fewer remain. This follows the dynamic sampling of DAPO~\citep{yu2025dapo} with one difference. DAPO also discards the groups in which every sample fails, since their advantages vanish under a binary reward, whereas our returns are graded, so the episodes of an all-failure group are still ranked and these groups are kept.

\subsubsection{Group-Relative Advantage over Episodes}

The returns of the episodes of a retained group $g$ are standardized,
\begin{equation}
    A_e=\frac{R_e-\mu_g}{\max(\sigma_g,\sigma_{\min})},
    \label{eq:grpo-advantage}
\end{equation}
where $\mu_g$ and $\sigma_g$ are the mean and the standard deviation of the returns of group $g$, as in the group-relative estimator of GRPO~\citep{shao2024deepseekmath}. An episode contributes many training decisions, and every response token of every retained decision
of episode $e$ receives the advantage $A_e$. Since the statistics are taken over episodes and not over decisions, a long episode does not weigh more in them. 

The floor $\sigma_{\min}=0.1$ applies to instruction following and ObjectNav. In an
all-failure group the returns differ only in the graded terms, and their standard deviation is usually far below $0.1$. Dividing by it would amplify these small differences to the scale of a group that contains successes and failures. The floor shrinks the advantages of such a group in proportion to its spread without discarding the group, and it leaves groups with a success unaffected, since their standard
deviation lies well above the floor. Tracking returns are continuous and use no floor.

\subsubsection{Decision-Level Samples and On-Policy Update}
\label{sec:rl-update}

Each retained decision forms one single-turn training sample, whose prompt is the compressed context $\mathbf{x}_t$ of that decision and whose response is the generated tokens, as in SFT. Because the compressed history resamples and re-pools frames as they age, the context of decision $t+1$ is not an extension of that of decision $t$, and a growing multi-turn transcript would condition the recomputed log-probabilities on
an input that differs from the one seen at generation time. 

For a batch $\mathcal{B}$ of episodes, the loss is
\begin{equation}
    \mathcal{L}_{\mathrm{RL}}(\theta)=-\frac{1}{N}\sum_{e\in\mathcal{B}}\sum_{t\in\mathcal{S}_e}A_e\log\pi_\theta(\mathbf{y}_t\mid\mathbf{x}_t),
    \label{eq:rl-loss}
\end{equation}
where $\mathcal{S}_e$ is the set of retained decisions of episode $e$ and $N$ is the number of response tokens in the
batch. Each update takes a single gradient step on all retained decisions, so that the policy that sampled the rollouts and the policy that is updated coincide. The importance ratio is then one, no ratio clipping applies, and the update is a policy gradient with a group baseline. Further steps on the same rollouts would save simulation but move the policy away from the distribution that generated them. During rollouts, responses are sampled at temperatures of $0.8$ for the pointing tokens and the first code level, $0.9$ for the second level, and $1.0$ for the third. Here and in Sec.~\ref{sec:opd}, $\pi_\theta$ and the teachers denote these tempered distributions over the full vocabulary, and all log-probabilities are recomputed under them. The vision encoder is frozen during RL.

\subsubsection{Selection of Training Decisions}
\label{sec:rl-selection}

An episode yields many decisions, and training on all of them would lengthen every policy update. We therefore retain a subset $\mathcal{S}_e$ of the decisions of each episode with an
event-based selector, for the specialists and the distillation students alike.
The events are termination, stop emission or stuck detection, collision, a heading change of at least $0.35\,$rad, and a reversal of geodesic progress of at least $0.1\,$m with respect to the nearest goal, or to the target person in tracking. An episode of at most $32$ decisions is kept entirely, whereas a longer one keeps $32$ decisions, with priority to the first and last decisions and to the decisions around each event.
Algorithm~\ref{alg:rl} summarizes one update of a specialist.

\begin{algorithm}[t]
\caption{One update of online RL for a task-family specialist}
\label{alg:rl}
\begin{algorithmic}[1]
\Require policy $\pi_\theta$ (initialized at $\theta_0$), per-source pools and quotas, $G=8$
\State Sample $48$ instances without replacement according to the source quotas
\State Roll out $G$ episodes per instance with $\pi_\theta$
\State Discard all-success groups and retain up to $32$ of the remaining groups in sampling order
\State Score each episode of the remaining groups with its terminal return $R_e$
\State Standardize the returns within each group into $A_e$ (Eq.~\eqref{eq:grpo-advantage})
\State Retain $\mathcal{S}_e$ in each episode with the event-based selector
\State Score the sampled tokens of every retained decision with $\pi_\theta$ and compute $\mathcal{L}_{\mathrm{RL}}$ (Eq.~\eqref{eq:rl-loss})
\State Update $\pi_\theta$ with one gradient step on $\mathcal{L}_{\mathrm{RL}}$
\end{algorithmic}
\end{algorithm}

\subsubsection{Task-Specific Terminal Rewards}
\label{sec:rl-rewards}

\begin{figure}[t]
    \centering
    \includegraphics[width=\columnwidth]{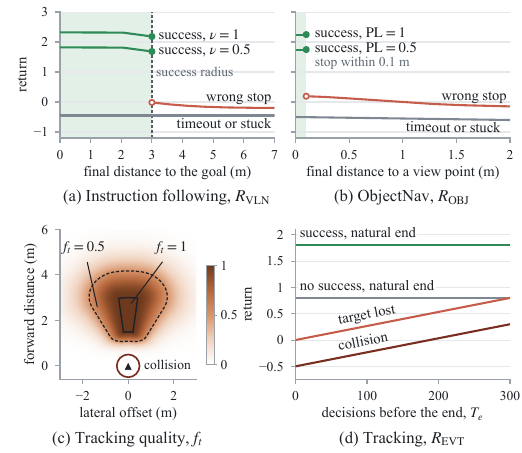}
    \caption{\textbf{Terminal rewards of the three task families.} (a) Instruction-following return against the final distance to the goal, for success at a path fidelity $\nu$ of $1$ and $0.5$ and for the other outcomes at $\nu=0.5$ (Eq.~\eqref{eq:reward-vln}). (b) ObjectNav return against the final distance to the nearest view point for an episode that starts $4\,$m from it, which fixes the progress $\eta$ at each distance, with success at a path efficiency $\mathrm{PL}$ of $1$ and $0.5$ (Eq.~\eqref{eq:reward-obj}). (c) Quality $f_t$ of a visible target around a follower that faces up, with the collision zone of $0.5\,$m outlined in red (Eq.~\eqref{eq:evt-quality}). (d) Tracking return against the number of decisions $T_e$ before the episode ends, with the per-decision term of Eq.~\eqref{eq:reward-evt} averaging $0.8$.}
    \label{fig:rewards}
\end{figure}

An instruction-following or ObjectNav episode ends in one of four outcomes: success, a wrong stop (a stop
outside the success radius), a timeout at the step budget, or a stuck truncation. Because
Eq.~\eqref{eq:grpo-advantage} ignores the scale and offset of the returns, the
rewards set the relative values of these outcomes and add graded terms only where
a group would otherwise be tied (Fig.~\ref{fig:rewards}). All distances are geodesic and in meters. Terminal
proximity is rewarded through the stop-gated kernel
\begin{equation}
    \kappa(d;w,r_0)=
    \begin{cases}
        \exp\!\big(-\max(d,r_0)^2/w\big), & \text{if the agent stops},\\
        0, & \text{otherwise},
    \end{cases}
    \label{eq:stop-kernel}
\end{equation}
where $d$ is the final distance to the goal, $w$ sets the width of the kernel, and
$r_0$ is the radius within which it is flat. An ungated kernel would reward
approaching the goal without stopping.

\paragraph{Instruction following}
Let $d_T$ be the distance from the final position to the goal, $P$ the executed
path, and $P^{\star}$ the reference path resampled every $0.25\,$m into
$|P^{\star}|$ points. Path fidelity is measured by the normalized dynamic time
warping~\citep{ilharco2019general}
$\nu=\exp\!\big({-}\mathrm{DTW}(P,P^{\star})/(3|P^{\star}|)\big)\in(0,1]$, where
$\mathrm{DTW}$ is the dynamic-time-warping distance between the two paths and the constant $3$ is the
success radius of $3.0\,$m. We use
\begin{equation}
    \begin{split}
        R_{\mathrm{VLN}}={}&0.5\,\kappa(d_T;9,2)\\
        &+\begin{cases}
            1+\nu, & \text{success},\\
            0.1\,\nu-0.25, & \text{wrong stop},\\
            0.1\,\nu-0.5, & \text{otherwise}.
        \end{cases}
    \end{split}
    \label{eq:reward-vln}
\end{equation}
Here ``otherwise'' covers timeouts and stuck truncations, which rank below every
wrong stop (Fig.~\ref{fig:rewards}(a)). The term $1+\nu$ gives up to twice the
reward for arrival along the described route, which discourages shortcuts that
ignore the instruction, and the term $0.1\,\nu$ ranks the episodes within each
failure tier.

\paragraph{Object goal navigation}
Success is declared when the agent stops within $0.1\,$m of a goal view point, and
view points lie within $1\,$m of the object. Let $d_0$ and $d_T$ be the initial and
final distances to the nearest view point and $\Lambda$ the executed path length.
The path efficiency $\mathrm{PL}=d_0/\max(d_0,\Lambda)$ is the contribution of a
successful episode to success weighted by path length
(SPL)~\citep{anderson2018evaluation}, and the progress
$\eta=\operatorname{clip}\big((d_0-d_T)/d_0,0,1\big)$ is the fraction of the
initial distance that was covered. We use
\begin{equation}
    \begin{split}
        R_{\mathrm{OBJ}}={}&0.25\,\kappa(d_T;1,0.1)\\
        &+\begin{cases}
            1+\mathrm{PL}, & \text{success},\\
            0.2\,\eta-0.25, & \text{wrong stop},\\
            0.2\,\eta-0.7, & \text{otherwise}.
        \end{cases}
    \end{split}
    \label{eq:reward-obj}
\end{equation}
Since ObjectNav prescribes no route, path efficiency replaces path fidelity, and a
short path to the object is rewarded more than an exhaustive sweep. The progress term grades failures and thereby reduces ties within all-failure groups. The narrow
kernel is nearly zero beyond two meters from the goal and thus ranks only the final approach (Fig.~\ref{fig:rewards}(b)).

\paragraph{Embodied visual tracking}
Since the target is a moving person, there is no goal to reach. During training, the
environment ends the episode when the target finishes its route, when the target is
lost, when the follower collides with the target, or after $T_{\max}=300$ decisions, whereas a stop holds the position of the follower and does not end the episode. The end of the route and the end of the budget are natural ends, and a loss or a collision is an early end. The target counts as lost when it is farther than
$6\,$m for $30$ consecutive decisions, and a collision is declared when the
follower comes closer than $0.5\,$m to it. Success requires the follower to be
within $1$--$3\,$m of the target and facing it at a natural end. At decision $t$
we read the visibility $v_t\in\{0,1\}$, bearing $\theta_t$, and range
$d_t$ of the target and compute the per-decision quality
$f_t=v_t\,\chi_{\mathrm{ang}}(\theta_t)\,\chi_{\mathrm{dist}}(d_t)$
(Fig.~\ref{fig:rewards}(c)), with
\begin{equation}
    \begin{gathered}
        \chi_{\mathrm{ang}}(\theta_t)=\exp\!\big({-[|\theta_t|-\theta_{\mathrm{tol}}]_+^2}/(2\sigma_{\mathrm{ang}}^{2})\big),\\
        \chi_{\mathrm{dist}}(d_t)=\exp\!\Big({-\frac{[d_{\mathrm{low}}-d_t]_+^2}{2\sigma_{\mathrm{near}}^{2}}-\frac{[d_t-d_{\mathrm{high}}]_+^2}{2\sigma_{\mathrm{far}}^{2}}}\Big),
    \end{gathered}
    \label{eq:evt-quality}
\end{equation}
where $[x]_+=\max(x,0)$ restricts each penalty to the amount by which the bearing or the range lies outside its limits. Both factors thus equal one within $\theta_{\mathrm{tol}}$ of the heading and inside the band
$[d_{\mathrm{low}},d_{\mathrm{high}}]$, with $\theta_{\mathrm{tol}}=0.14\,$rad, $\sigma_{\mathrm{ang}}=0.35\,$rad,
$[d_{\mathrm{low}},d_{\mathrm{high}}]=[1.5,3.0]\,$m, $\sigma_{\mathrm{near}}=0.35\,$m, and
$\sigma_{\mathrm{far}}=1.0\,$m. A second term $m_t\in[0,1]$
compares the waypoints emitted at decision $t$ with those of a privileged oracle queried in the same state. The oracle sees no image but reads the ground-truth poses of the follower and the target and the navigation mesh of the scene, and it follows the shortest path on the mesh toward the target until it is $1.2\,$m short of it. With $\epsilon_i$ and $\phi_i$ the position and heading differences between the $i$-th decoded waypoint and the $i$-th oracle waypoint,
\begin{equation}
    m_t=\frac{\sum_{i=1}^{10}\gamma^{\,i-1}\exp\!\big({-(\epsilon_i^{2}+\lambda_m^{2}\phi_i^{2})/(2\sigma_m^{2})}\big)}{\sum_{i=1}^{10}\gamma^{\,i-1}},
    \label{eq:evt-motion}
\end{equation}
where $\sigma_m=0.2\,$m, $\lambda_m=0.3\,$m/rad, and the discount $\gamma=0.8$ gives the first waypoint $22\%$ of the weight and the last $3\%$. With the indicator function
$\mathds{1}[\cdot]$, the return is
\begin{equation}
    \begin{aligned}
        R_{\mathrm{EVT}}=\;&\mathds{1}[\text{success}]-0.5\,\mathds{1}[\text{collision}]\\
        &+\frac{1}{T_{\mathrm{norm}}}\sum_{t=1}^{T_e}\big(0.7\,f_t+0.3\,m_t\big),
    \end{aligned}
    \label{eq:reward-evt}
\end{equation}
where $T_{\mathrm{norm}}=T_e$ at a natural end and $T_{\mathrm{norm}}=T_{\max}$ at
an early end. Unexecuted decisions thus count as zero quality, and ending early is not rewarded (Fig.~\ref{fig:rewards}(d)).

\subsection{Multi-Teacher On-Policy Distillation}
\label{sec:opd}

\begin{figure*}[!t]
    \centering
    \includegraphics[width=\textwidth]{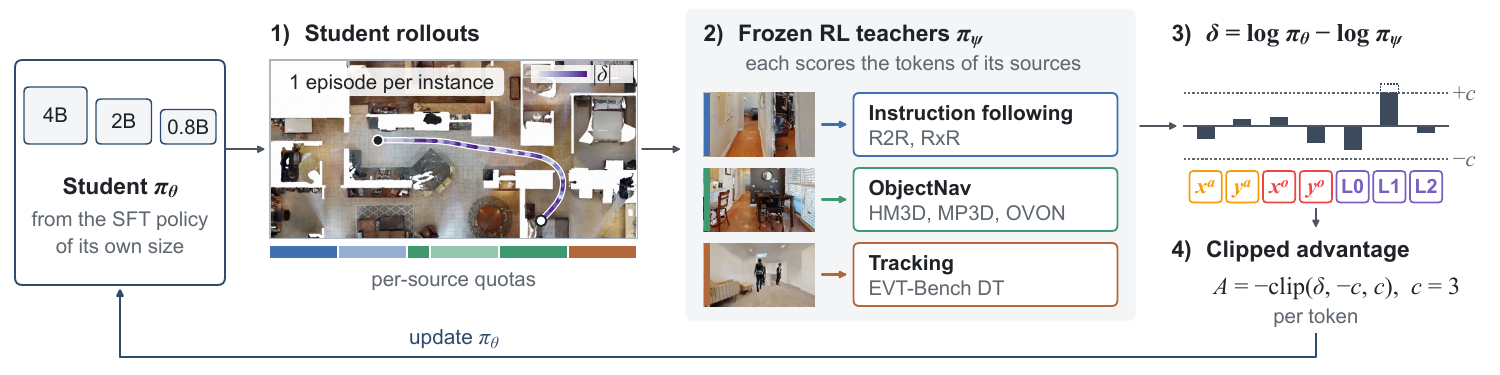}
    \caption{\textbf{Multi-teacher on-policy distillation.} A student of 4B, 2B, or 0.8B parameters 1) rolls out one episode per instance under fixed per-source quotas. 2) The frozen RL teacher of the episode's data source scores the tokens that the student sampled at its retained decisions. 3) Each token yields the log-ratio $\delta$, and 4) the student follows the clipped per-token advantage. }
    \label{fig:opd-pipeline}
\end{figure*}

Since online RL yields one specialist per task family rather than one model, we merge the three
specialists into a single student by OPD~\citep{agarwal2024gkd}
from multiple task-specific teachers~\citep{xiaomi2026mimov2flash,ma2026mopd}
(Fig.~\ref{fig:opd-pipeline}). The student acts in the simulator with its own
policy and, on the states it visits, is trained toward the teacher responsible
for the current task. In this way, teachers trained with different rewards and schedules are merged without a joint objective. Since the teachers enter only through the probabilities that they assign to the student's tokens, a teacher could in principle be replaced by a stronger one, and the teacher of a new task family could join a later distillation. The same procedure also distills the teachers into smaller students.

\subsubsection{Teachers, Routing, and Objective}

The teachers are the frozen RL specialists, one per task family, and each student is initialized from the SFT policy of its own size. Each instance $\xi$ is routed by its data source to one
teacher, denoted $\pi_{\psi(\xi)}$, or $\pi_\psi$ when $\xi$ is clear. R2R and RxR go
to the instruction-following teacher, HM3D v1, MP3D, and HM3D-OVON to the ObjectNav teacher, and
EVT-Bench DT to the tracking teacher. Every retained decision of an episode on $\xi$
is scored by this teacher alone, and the distributions of different teachers are thus never mixed.

The distillation pool is the union of the RL pools of the three teachers. Each update draws fixed per-source quotas of instances
without replacement, and we write
$\mathcal{D}_{\mathrm{OPD}}$ for this mixture. The student rolls out one episode per
instance, no episode is discarded, and the event-based selector retains the training decisions. The student minimizes the reverse KL divergence to the
routed teacher at every retained decision and response position,
\begin{equation}
    \begin{split}
        &\min_\theta\ \mathbb{E}_{\xi\sim\mathcal{D}_{\mathrm{OPD}},\,e\sim\pi_\theta}\Big[\sum_{t\in\mathcal{S}_e}\sum_{j=1}^{|\mathbf{y}_t|}\\
        &\qquad D_{\mathrm{KL}}\big(\pi_\theta(\cdot\mid\mathbf{x}_{t,j})\,\Vert\,\pi_{\psi(\xi)}(\cdot\mid\mathbf{x}_{t,j})\big)\Big].
    \end{split}
    \label{eq:opd-objective}
\end{equation}
Here $\mathbf{x}_{t,j}=(\mathbf{x}_t,y_{t,<j})$ is the input of the $j$-th generated token $y_{t,j}$ of
decision $t$. As in standard on-policy distillation, the gradient does not pass through the state
distribution, and there is no discounting across decisions.

\subsubsection{Loss and Implementation}

\begin{figure*}[t]
    \centering
    \includegraphics[width=\textwidth]{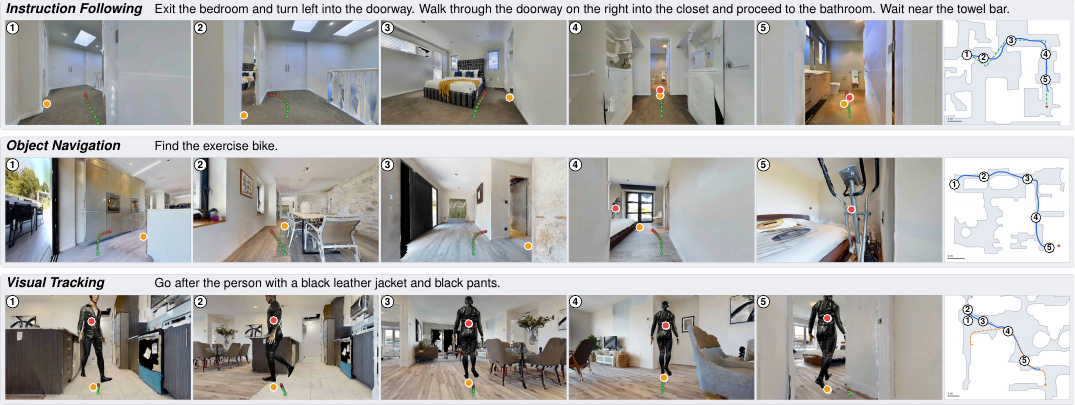}
    \caption{\textbf{Episodes of the three task families in simulation.} Each row is one successful episode of the 4B student with the monocular camera, on R2R, the unseen split of HM3D-OVON, and DT. The five first-person frames are taken at the numbered positions of the map on the right. In a frame, the small dots are the predicted waypoints, from green (near) to red (far), and the larger dots are the affordance point (orange) and the object point (red), which is absent while the goal is out of view. On the maps, the blue line is the path of the robot, the green dashed line the reference path, the red star the goal, and the orange dashed line the path of the tracked person.}
    \label{fig:qualitative}
\end{figure*}

In OPD, the log-ratio of the student to the routed teacher on a sampled token is
$\delta_{t,j}=\log\pi_\theta(y_{t,j}\mid\mathbf{x}_{t,j})-\log\pi_\psi(y_{t,j}\mid\mathbf{x}_{t,j})$.
A negative $\delta_{t,j}$ means that the teacher assigns the sampled token a higher
probability than the student. Eq.~\eqref{eq:opd-objective} is optimized through a per-token loss that is differentiated through $\delta$ on the student's samples. The sample estimators $\mathrm{K}_1=\delta$, $\mathrm{K}_2=\tfrac{1}{2}\delta^2$, and $\mathrm{K}_3=e^{-\delta}+\delta-1$ of the KL divergence are not interchangeable as such a loss. In expectation over $\pi_\theta$, the gradient of $\mathrm{K}_1$ vanishes and that of $\mathrm{K}_3$ is the gradient of the forward divergence $D_{\mathrm{KL}}(\pi_\psi\Vert\pi_\theta)$, whereas that of $\mathrm{K}_2$ is the gradient of the reverse divergence of Eq.~\eqref{eq:opd-objective}, since $\mathbb{E}_{\pi_\theta}[\delta\,\nabla_\theta\log\pi_\theta]=\nabla_\theta D_{\mathrm{KL}}(\pi_\theta\Vert\pi_\psi)$. We therefore use a clipped form of $\mathrm{K}_2$ and minimize
\begin{equation}
    \begin{gathered}
        \mathcal{L}_{\mathrm{OPD}}(\theta)=\frac{1}{N}\sum_{e\in\mathcal{B}}\sum_{t\in\mathcal{S}_e}\sum_{j=1}^{|\mathbf{y}_t|}\ell_c(\delta_{t,j}),\\
        \ell_c(\delta)=
        \begin{cases}
            \tfrac{1}{2}\delta^2, & |\delta|\le c,\\
            c\,|\delta|-\tfrac{1}{2}c^2, & |\delta|>c,
        \end{cases}
    \end{gathered}
    \label{eq:opd-loss}
\end{equation}
with $c=3$. On a sampled
token, the gradient of $\ell_c$ is
$\operatorname{clip}(\delta_{t,j},-c,c)\,\nabla_\theta\log\pi_\theta$, which
equals the gradient of $\mathrm{K}_2$ for $|\delta_{t,j}|\le c$ and bounds the update
of tail tokens otherwise.

The gradient of Eq.~\eqref{eq:opd-loss} is thus that of the policy-gradient loss of Eq.~\eqref{eq:rl-loss}, with the per-token advantage $-\operatorname{clip}(\delta_{t,j},-c,c)$ in place of the episode advantage $A_e$. The advantage corresponds to the two-sided advantage clipping of MOPD~\citep{ma2026mopd}. Our student update uses $\mathcal{L}_{\mathrm{OPD}}$ alone, with no task reward, so that the reward designs act on the student only through its teachers. Every retained token carries the same weight, and each task family therefore contributes to an update in proportion to its retained tokens.
Algorithm~\ref{alg:opd} summarizes one update.

\begin{algorithm}[t]
\caption{One update of multi-teacher on-policy distillation}
\label{alg:opd}
\begin{algorithmic}[1]
\Require student $\pi_\theta$ (initialized at $\theta_0$), frozen teachers, per-source pools and quotas, $c=3$
\State Draw the per-source quotas of instances without replacement
\State Roll out one episode per instance with $\pi_\theta$
\State Retain $\mathcal{S}_e$ in each episode with the event-based selector
\State Score the sampled tokens of every retained decision with $\pi_\theta$ and with the routed teacher $\pi_{\psi(\xi)}$
\State Compute $\delta_{t,j}$ and $\mathcal{L}_{\mathrm{OPD}}$ 
\State Update $\pi_\theta$ with $\mathcal{L}_{\mathrm{OPD}}$
\end{algorithmic}
\end{algorithm}

\subsubsection{Distillation into a Smaller Student}
\label{sec:opd-small}

Eq.~\eqref{eq:opd-objective} relates the student to a teacher only through the
probabilities that both assign to the same tokens in the same context, so that the student need not have the size or the parameters of its teachers. We use this to distill the Qwen3.5-4B teachers into 2B and 0.8B students, which share the pointing prefix and the RVQ action tokens of the teachers and start from
SFT checkpoints of their own size. Only the instruction, the observations, and the
sampled tokens pass to the routed teacher, which encodes the observation history of
a smaller student with its own 4B vision encoder, whereas the 4B student shares its frozen vision encoder with the teachers. The loss, the routing rule, and
Algorithm~\ref{alg:opd} are shared across sizes.

%% file: section/experiments.tex
\section{Experiments}

\input{table/vln_ce}
\input{table/objectnav}
\subsection{Experimental Setup}

\subsubsection{Benchmarks and Protocol}
\label{sec:protocol}
We evaluate on ten public simulation benchmarks in three task families. Instruction following uses the val-unseen splits of R2R~\citep{anderson2018vision} and RxR~\citep{ku2020room} in continuous environments (VLN-CE)~\citep{Krantz2020BeyondTN}, ObjectNav uses MP3D~\citep{chang2017matterport3d}, HM3D v1, and HM3D v2~\citep{ramakrishnan2021hm3d,batra2020objectnav} and, for open-vocabulary goals, the seen, synonyms, and unseen splits of HM3D-OVON~\citep{yokoyama2024hm3d}, and tracking uses the single-target tracking (STT) and distracted tracking (DT) settings of EVT-Bench~\citep{wang2025trackvla}.

The Qwen3.5 policies decode greedily and are evaluated with a monocular RGB camera and with a panoramic camera, executing three waypoints per decision in instruction following and ObjectNav and one in tracking. Monocular navigation uses a $120^\circ$ horizontal field of view, a camera height of $0.88\,$m, and $480\times270$ rendered images. The panoramic evaluations replace this camera by a $768\times384$ equirectangular panorama at the same height with zero pitch. Each specialist is reported at the checkpoint with the highest panoramic success rate (SR) on R2R, MP3D, or DT within the first 400 RL steps, and all benchmarks of its task family and both cameras use that checkpoint.

\subsubsection{Compared Models and Baselines}
Tabs.~\ref{tab:vln-ce}--\ref{tab:evt-bench} report the Qwen3.5-4B implementation of \ours with a monocular and with a panoramic camera, each as the supervised policy (SFT), its task-family specialists (SFT+RL), and the 4B student distilled from them (SFT+MOPD). Baselines include modular systems, task-specific policies, and generalist VLM/VLA navigation policies. Input groups follow the camera of each reported result. Tab.~\ref{tab:vln-ce} reports depth and odometry inputs, and monocular rankings include RGB-D methods. Training data, model size, execution horizon, and episode filtering also differ.

\subsubsection{Metrics}
We report SR on every benchmark. Instruction following adds navigation error (NE, in meters), oracle success rate (OS), SPL, and normalized dynamic time warping (nDTW)~\citep{ilharco2019general}, ObjectNav adds SPL, and EVT adds tracking rate (TR) and collision rate (CR)~\citep{wang2025trackvla}. All metrics except NE are percentages, and differences are in percentage points.

\subsection{Comparison with Prior Methods}
\label{sec:sota}
Tabs.~\ref{tab:vln-ce}--\ref{tab:evt-bench} compare the specialists and the 4B student with prior methods. \ours uses RGB frames alone, without depth or odometry. With the panoramic camera, the specialists exceed every listed prior method in SR on eight of the ten benchmarks, and with the monocular camera they lead the monocular methods on eight. The 4B student, one policy for all ten benchmarks, exceeds every listed prior method in SR on all benchmarks except STT and DT with the panoramic camera. The SFT policy alone is below the best listed prior method on every benchmark with either camera, so these margins come from post-training. Fig.~\ref{fig:qualitative} shows one episode of the 4B student per task family.

\subsubsection{Instruction Following}
With the panoramic camera, the instruction-following specialist and the 4B student have the highest SR of all listed methods on R2R and RxR, and both lead the multi-view methods on every reported metric (Tab.~\ref{tab:vln-ce}). The margin over the best other multi-view method is larger on RxR, 7.3 SR points for the student against 2.2 on R2R. With the monocular camera, both have the highest SR on RxR and are within one SR point of the best monocular method on R2R.

\subsubsection{Object Goal Navigation}
With the panoramic camera, the ObjectNav specialist and the 4B student exceed every listed prior method in SR on MP3D, HM3D v1, and HM3D v2 (Tab.~\ref{tab:objectnav}) and on the seen, synonyms, and unseen splits of HM3D-OVON, where they also have the highest SPL (Tab.~\ref{tab:hm3d-ovon}). Post-training matters most in this task family. On MP3D and the OVON splits, the SFT policy is 11.7 to 21.0 SR points below the best prior method, and the specialist is 3.6 to 8.2 points above it. An episode on these benchmarks is a search through a large or unfamiliar scene that must end with a stop at the right object, and its outcome hinges on a few decisions. A token-level imitation loss weighs these decisions like all others, whereas the terminal return credits them through the outcome of the episode. With the monocular camera, the specialist leads the monocular methods in SR on five of the six benchmarks, HM3D v2 being the exception.

\subsubsection{Embodied Visual Tracking}
With the monocular camera, the tracking specialist has the highest SR of all listed methods on STT and DT (Tab.~\ref{tab:evt-bench}), and on DT it exceeds the best prior method by 1.6 SR points with the lowest collision rate of the monocular group. DT is the setting on which the specialist is trained, and its return penalizes a collision and ranks a rollout low in its group when it drifts to a distractor or closes in on the target. The monocular 4B student trails the best monocular prior method by at most 1.1 SR points. STT is close to saturation, since several recent methods exceed 90\% SR, and with the panoramic camera both policies are within one SR point of the best prior method on either setting.

\input{table/hm3d_ovon}
\input{table/evt_bench}

\subsection{Effect of Reinforcement Learning}
\label{sec:rl-results}\label{sec:qwen35-results}\label{sec:qwen35-pano-results}
\begin{figure*}[t]
    \centering
    \includegraphics[width=\textwidth]{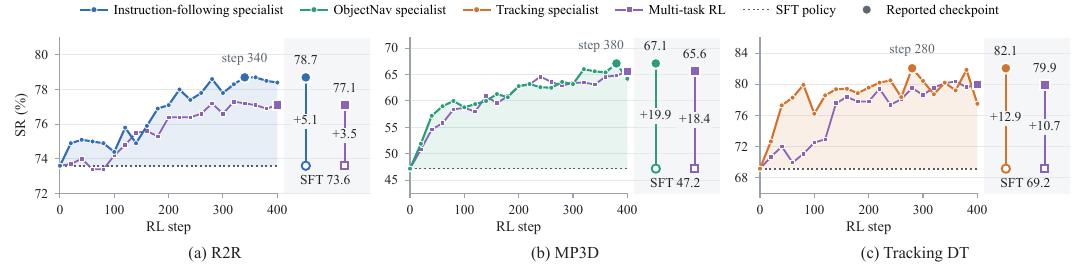}
    \caption{\textbf{Benchmark success rate during Qwen3.5-4B RL training.} Each panel shows the specialist of one task family and a multi-task RL policy on R2R, MP3D, or Tracking DT, evaluated with the panoramic camera. Step 0 and the dotted line give the shared SFT initialization. The large circles are the reported checkpoints of the specialists at steps 340, 380, and 280, and the large squares mark the multi-task policy at step 400. The shaded strip at the right of each panel summarizes both policies as stems from the SR of the SFT policy to the SR of these checkpoints, with the gain in SR points on each stem.}
    \label{fig:qwen35-rl}
\end{figure*}
Fig.~\ref{fig:qwen35-rl} shows the SR of the three specialists with the panoramic camera during RL training, and Tabs.~\ref{tab:vln-ce}--\ref{tab:evt-bench} pair each specialist with its SFT policy. RL raises the SR on all ten benchmarks with both cameras. The size of the gain differs most within ObjectNav. With the panoramic camera, it is 18.5 to 25.0 points on MP3D and the three OVON splits, where the SFT policy succeeds in fewer than half of the episodes, and only 2.4 and 3.8 points on HM3D v1 and v2, where it already succeeds in about four of five. This pattern is consistent with the estimator, since the group-relative advantage draws its signal from groups in which some rollouts succeed and others fail, and such groups become rare once most rollouts of an instance succeed.

The other metrics show what the specialists learn. In instruction following, the oracle success on R2R rises together with the SR, so the specialist reaches the goal region in more episodes instead of only stopping more reliably inside it, and the nDTW on RxR rises as well, as the path-fidelity term of the return intends. In tracking, the gain on DT is nearly twice that on STT with either camera, and the collision rate on DT falls from 6.98 to 2.78 with the monocular camera, which is the outcome that the return penalizes directly. In ObjectNav, the gain is larger on the OVON unseen split than on the seen split, although the goal categories of the unseen split do not occur in the training split.

The camera also explains part of the pattern. On MP3D and the three OVON splits, the SFT policy is 5.6 to 10.3 points lower with the panoramic camera than with the monocular one, although the panorama shows more of the scene. A likely reason is that a panorama shows the goal, or an object that resembles it, from far away, and the SFT policy then stops instead of first approaching it. The return of RL counts a stop outside the success radius as a failure and thus penalizes this behavior.

Fig.~\ref{fig:qwen35-rl} also shows a multi-task RL policy, which starts from the same SFT policy and is trained on the instances of all three task families with the rewards and settings of the three specialists, without joint tuning. At step 400, it is 1.5 to 2.2 SR points below the reported specialists on the three benchmarks, and it is also below the 4B student on all three (Tab.~\ref{tab:ablation-scheme}). A likely reason is that the three families share every update in this run, so that one gradient step has to serve three returns at once. Training the specialists separately avoids this compromise and leaves the merging to distillation, which needs no reward.

\subsection{Multi-Teacher On-Policy Distillation}
\label{sec:qwen35-mopd}\label{sec:distill-results}\label{sec:opd-results}

\begin{figure*}[t]
    \centering
    \includegraphics[width=\textwidth]{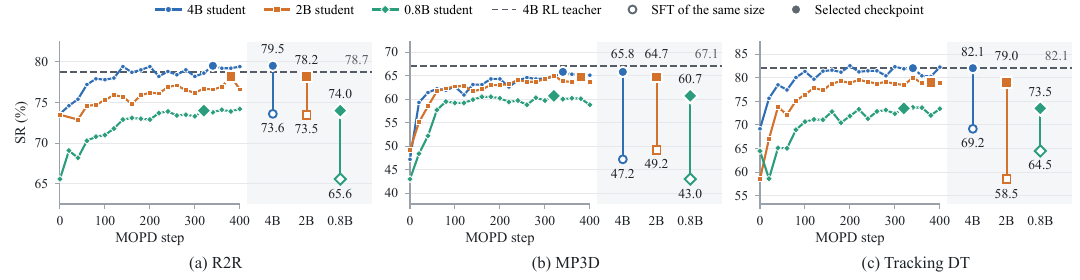}
    \caption{\textbf{MOPD at three student sizes.} Success rate of the 4B, 2B, and 0.8B students on R2R, MP3D, and Tracking DT during MOPD, evaluated with the panoramic camera. Each curve starts at step 0 from the SFT policy of its size, and the dashed lines give the 4B RL teacher of each task family at its reported checkpoint, with its SR at the right end. The large marker of each student is its selected checkpoint. The shaded strip at the right of each panel summarizes each student as a stem from the SR of its SFT policy (open marker) to the SR of this checkpoint (filled marker).}
    \label{fig:qwen35-mopd-pano}
\end{figure*}
\input{table/mopd_all_settings}

We distill the three specialists, each at its reported checkpoint, into students of 4B, 2B, and 0.8B parameters, each trained from the SFT policy of its size, with the camera of each instance drawn as in RL. Fig.~\ref{fig:qwen35-mopd-pano} shows the SR of the students next to the teachers, and each student is reported at the step with its highest mean SR on R2R, MP3D, and DT.

One 4B student nearly matches each teacher on the benchmark of its task family, being above the instruction-following teacher on R2R, on par with the tracking teacher on DT, and 1.3 points below the ObjectNav teacher on MP3D. Its mean SR on the three benchmarks is 75.8, against 76.0 for the three teachers taken each on the benchmark of its own task family and 63.3 for the SFT policy, and as one policy it has the highest mean SR of the 4B policies in Tab.~\ref{tab:ablation-scheme}. It reaches this level with one rollout per instance and without any task reward, because the routed teacher supplies a target for every token at the states that the student itself visits, whereas RL must infer the direction of improvement from the returns of a group. Because each instance is scored by a single teacher, the student also never has to trade one return against another, as an update of multi-task RL does. The smaller students improve by similar margins, and over the SFT policy of the same size the mean SR rises by 12.5, 13.6, and 11.7 points for the 4B, 2B, and 0.8B students.

Tab.~\ref{tab:mopd-all} evaluates the same checkpoints on all ten benchmarks with the panoramic camera. The 4B student stays within 1.6 SR points of the corresponding teacher on all ten, although seven of them play no part in the choice of its checkpoint, and with the monocular camera it stays within 2.5 points (Tabs.~\ref{tab:vln-ce}--\ref{tab:evt-bench}). Between the two cameras, the panorama gives the same student 1.4 to 4.2 more SR points on the instruction-following and ObjectNav benchmarks, whereas on STT and DT the two cameras differ by at most 0.6 points. The wider view thus helps where the policy must search or find landmarks, and it matters little while the target stays in front of the robot.

The smaller students fall further behind the teachers, and the loss is uneven across benchmarks. The 0.8B student stays within 1.0 and 1.9 points of the teachers on STT and HM3D v1, whereas its largest deficits are 12.0 points on the OVON unseen split, 8.6 on DT, and 7.3 on RxR. These three benchmarks rely most on recognizing categories absent from training, on telling the target from distractors, and on following long instructions, which suggests that model size limits visual and language understanding more than the navigation behavior that distillation transfers. The 2B student nevertheless has a higher SR than the 4B SFT policy of Tabs.~\ref{tab:vln-ce}--\ref{tab:evt-bench} on all ten benchmarks and than every listed prior method on six, and the 0.8B student is above that policy on eight benchmarks and within one point of it on the other two. These results come from one training run per size.

\subsection{Ablation Studies}
\label{sec:ablation}

\subsubsection{Post-Training Scheme}
\input{table/ablation_scheme}
Tab.~\ref{tab:ablation-scheme} compares the post-training schemes on R2R, MP3D, and DT with the panoramic camera. Each specialist gains mainly on the benchmark of its own task family and stays within a few points of the SFT policy on the other two, so that no specialist is a generalist and the three have to be merged. Averaging their parameters, as in model soups~\citep{wortsman2022soups}, already gives one policy that keeps about half of the gain on R2R and two thirds of it on MP3D and DT, which shows that the specialists stay close enough to their common initialization to be merged. The average nevertheless remains 2.7 to 6.0 points below each specialist on its own benchmark. It is taken in parameter space, whereas MOPD merges in the space of behavior, by training the student at the states that it visits toward the specialist responsible for the task, and thereby recovers each specialist to within 1.3 points.

Multi-task RL starts from the SFT policy of the same size, uses the configuration of the multi-task run of Sec.~\ref{sec:rl-results}, and is trained on the same amount of data as each RL specialist. At all three sizes the MOPD student has the highest mean SR, and multi-task RL is ahead of it only on DT at 2B, by 1.0 point. The margin is largest for the 0.8B policy, 3.1 points in the mean, and comes mainly from DT, where multi-task RL adds 1.7 points to the 0.8B SFT policy and distillation adds 9.0. On this benchmark the smallest policy thus learns more from the 4B teachers than from its own returns.

\subsubsection{RL Design}
\input{table/ablation_rl}
Tab.~\ref{tab:ablation-rl} ablates the design of online RL on the ObjectNav specialist, whose gain over the SFT policy is the largest, and every variant is below the specialist on both benchmarks. The components of sampling, advantage, and reward serve one purpose, which is to keep the gradient on the groups that separate success from failure. Among the design variants, keeping the all-success groups costs the most on MP3D, 5.6 points. The episodes of such a group differ only in path efficiency, and the standardization scales these differences up toward the contrast between a success and a failure, so that part of every update is spent on ranking episodes that already succeed. A binary success reward costs the most on the OVON unseen split, 4.3 points, because it leaves an all-failure group without any advantage and no longer distinguishes short paths from long ones. Without the floor $\sigma_{\min}$, the small graded differences inside an all-failure group are amplified to full scale, and SR falls by 3.2 and 1.8 points.

The remaining rows concern cost and data. Training on all decisions does not raise SR on either benchmark, while one RL step, with its rollouts and its update, takes on average 22.2 minutes instead of 16.8 minutes on one node, so the event-based selection shortens a step by about a quarter and loses no SR. Training on one eighth of the scenes lowers SR by 6.1 points on MP3D and 2.5 on OVON unseen, and SR rises with the number of scenes on both benchmarks, so that the specialist benefits from the diversity of the scenes and not only from the number of rollouts. Even so, every variant stays far above the SFT policy, by at least 13.8 points on MP3D and 20.7 on OVON unseen. Most of the gain thus comes from online RL itself, and on MP3D the design choices and the scene diversity contribute up to 5.6 and 6.1 points on top of it.

\subsubsection{Backbone of SFT}
\input{table/ablation_backbone}
Tab.~\ref{tab:ablation-backbone} compares the 4B student with the 4B student of an implementation on Qwen3-VL~\citep{bai2025qwen3vl} on the ten benchmarks, with a monocular camera. The Qwen3.5 student has a higher SR on eight of the ten benchmarks, by 1.3 to 7.8 points. A likely reason is the stronger multimodal pretraining of the backbone, since Qwen3.5 fuses text and vision early, is pretrained on more visual and video data, and outperforms Qwen3-VL at a similar scale~\citep{qwen2026qwen35}.

\subsection{Inference Latency}
\label{sec:latency}

\begin{figure}[t]
    \centering
    \includegraphics[width=\columnwidth]{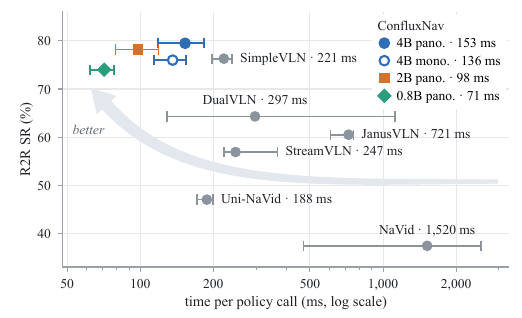}
    \caption{\textbf{Accuracy and latency.} Success rate on the R2R benchmark (Tabs.~\ref{tab:vln-ce} and~\ref{tab:mopd-all}) against the wall-clock time of one policy call. Markers give the mean and bars the 10th to 90th percentiles. All baselines have 7B parameters except SimpleVLN (4B). DualVLN mixes System-1 calls ($153$\,ms) and System-2 replanning calls ($1{,}084$\,ms).}
    \label{fig:latency}
\end{figure}

Fig.~\ref{fig:latency} compares the latency of one policy call of \ours with that of six open-source navigation VLMs under one protocol. A call starts from the RGB input and ends with the parsed action, and it includes image preprocessing, vision encoding, language-model prefill and decoding, and action parsing. Every method runs in closed loop on ten R2R val-unseen episodes in the same simulator, with batch size~1 and at most 500 steps per episode, each a move of at most $0.25$\,m or a turn of at most $30^\circ$. Each method is timed with one NVIDIA RTX PRO 5000 Blackwell GPU to itself.

The baselines and the monocular configuration of \ours receive the $480\times270$ frames of the monocular camera, and the panoramic configurations receive panoramic frames. Each baseline uses its official checkpoint, inference code, decoding settings, and history length. Under this protocol, all four configurations of \ours, namely the 4B student with either camera and the 2B and 0.8B students with the panoramic camera, are faster than every baseline. They also have a clear advantage in R2R SR over the five open-source 7B baselines, which even the 2B and 0.8B students exceed by at least 13.9 and 9.7 points.

\subsection{Real-World Deployment}
\label{sec:real-world}

\begin{figure*}[t]
    \centering
    \includegraphics[width=\textwidth]{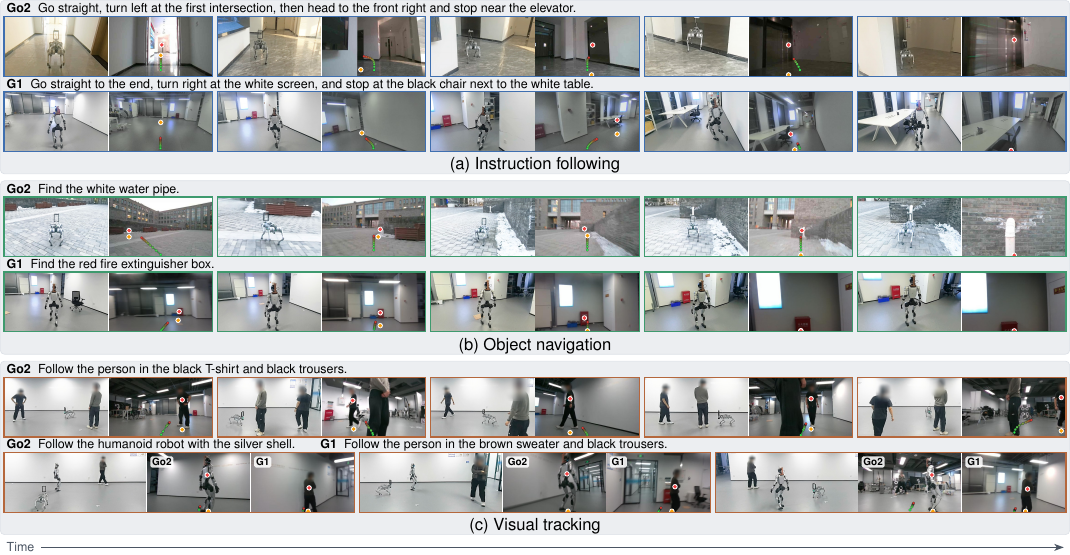}
    \caption{\textbf{Episodes of the three task families on the two robots.} Each row is one episode, with time running from left to right. A box holds a third-person photo and, to its right, the frame of the robot camera at that moment, with the waypoints and the two points drawn as in Fig.~\ref{fig:qualitative}. The last box of each row in (a) and (b) shows the robot at its final position. In the second row of (c), the Go2 follows the G1 while the G1 follows a person, and each box holds one photo and the camera frames of both robots.}
    \label{fig:real-world}
\end{figure*}

\input{table/real_latency}

\subsubsection{Setup and Inference Latency}
We deploy the same model, the 4B student, on a Unitree Go2 quadruped and a Unitree G1 humanoid (Fig.~\ref{fig:teaser}(d)), and time it with the live monocular camera of the Go2. An onboard NVIDIA Jetson rotates each camera frame, resizes it to $480\times270$ as in simulation, JPEG-encodes it, and sends it over a direct Tailscale connection to a server, where one NVIDIA GeForce RTX~4090 GPU runs the policy with vLLM~\citep{kwon2023efficient} in bfloat16 precision with CUDA graphs. To shorten each call without further training, the server caches the vision-encoder features of frame pairs shared by consecutive calls and stops decoding after the last action token. From the start of the processing of a camera frame to the receipt of the navigation plan on the Jetson, the stages add up to $269.6$\,ms on average (Tab.~\ref{tab:real-latency}). The camera captures frames at 15\,Hz asynchronously to the policy, so a processed frame waits for the inference loop before the Jetson sends it.

\subsubsection{Path-Following Controller}
The server returns the decoded action chunk, 10 waypoints in the body frame of the robot at the moment the input frame was captured. An onboard nonlinear model predictive controller converts them into velocity commands. Because the robot keeps moving while the policy runs, the controller anchors the new waypoints in the odometry frame with the odometry pose at capture and re-expresses them in the current body frame at every control cycle. A waypoint $\mathbf{T}^{c}\in\mathrm{SE}(2)$ thus becomes $\hat{\mathbf{T}}^{-1}\hat{\mathbf{T}}_{c}\mathbf{T}^{c}$, where $\hat{\mathbf{T}}_{c}$ and $\hat{\mathbf{T}}$ are the odometry poses of the body at capture and at the current cycle.

At each control cycle, the controller takes the five waypoints after the one closest to the current pose as reference poses $\bar{\mathbf{s}}_1,\ldots,\bar{\mathbf{s}}_5$. With the predicted pose $\mathbf{s}_h=(x_h,y_h,\theta_h)^{\top}$ in the current body frame and the control $\mathbf{u}_h=(v_h,\omega_h)^{\top}$ of forward velocity and yaw rate, it solves
\begin{equation}
    \begin{aligned}
        \min_{\mathbf{u}_0,\ldots,\mathbf{u}_4}\quad & \sum_{h=0}^{4}\Big(\big\|\mathbf{s}_{h+1}-\bar{\mathbf{s}}_{h+1}\big\|_{\mathbf{Q}}^{2}+\big\|\mathbf{u}_h\big\|_{\mathbf{R}}^{2}\Big)\\
        \text{s.t.}\quad & \mathbf{s}_{h+1}=\mathbf{s}_h+\Delta t\,\big(v_h\cos\theta_h,\,v_h\sin\theta_h,\,\omega_h\big)^{\top},
    \end{aligned}
    \label{eq:nmpc}
\end{equation}
from $\mathbf{s}_0=\mathbf{0}$, with $\Delta t=0.1$\,s, the interval between waypoints, $\mathbf{Q}=\operatorname{diag}(10,10,1)$, and $\mathbf{R}=\operatorname{diag}(0.1,0.1)$, under bounds on both velocities and on their change per step.

\subsubsection{Real-Robot Results}
Fig.~\ref{fig:real-world} shows two episodes per task family, all of which run the same model on two robots whose cameras sit at different heights. In Fig.~\ref{fig:real-world}(a), each robot carries out an instruction that chains several clauses and stops at the place that the last clause names. In Fig.~\ref{fig:real-world}(b), the Go2 searches outdoors on pavement with patches of snow and the G1 indoors, and in both episodes the object point comes to lie on the named object and the policy stops in front of it. In the first row of Fig.~\ref{fig:real-world}(c), a distractor walks in front of the robot throughout the episode, at times closer to its camera than the target, and the Go2 nevertheless keeps the object point on the person named by the instruction and follows that person. In the second row the Go2 follows the G1, a target that the tracking data, which contain only people, do not include.

We also measure success rates on the two robots. In instruction following and in ObjectNav, both robots receive the same instruction, and each robot runs five trials. With the instruction in the second row of Fig.~\ref{fig:real-world}(a), the Go2 succeeds in all five trials and the G1 in four of five. The one failure is a collision at a wall corner: the arms of the humanoid swing as it walks, and an arm hits the corner during the turn. With ``Find the red fire extinguisher box'', started from different positions in the room, both robots succeed in all five trials. In tracking, a trial lasts 30\,s, with a single target or with a distractor. In all five trials the robot follows the target named by the instruction to the end and never loses it.

%% file: table/vln_ce.tex
\begin{table*}[t]
    \centering
    \footnotesize
    \setlength{\tabcolsep}{2.1pt}
    \caption{\textbf{Performance on continuous vision-and-language navigation.} R2R~\citep{anderson2018vision} and RxR~\citep{ku2020room} val-unseen in continuous environments~\citep{Krantz2020BeyondTN}. S.RGB, Pano., Depth, and Odom. denote single-view RGB, panoramic or multi-camera RGB, depth, and odometry. SFT+RL is the instruction-following specialist, and SFT+MOPD is the 4B student distilled from the three specialists. Bold/underline: best/second-best reported values among the monocular rows and among the multi-view rows, each including the rows of \ours with that camera.}
    \label{tab:vln-ce}
    \begin{tabular}{lcccccccccccc}
        \toprule
        \multirow{2}{*}{\textbf{Method}} & \multicolumn{4}{c}{\textbf{Observation}} & \multicolumn{4}{c}{\textbf{R2R Val-Unseen}} & \multicolumn{4}{c}{\textbf{RxR Val-Unseen}} \\
        \cmidrule(lr){2-5} \cmidrule(lr){6-9} \cmidrule(lr){10-13}
        & \textbf{S.RGB} & \textbf{Pano.} & \textbf{Depth} & \textbf{Odom.} & \textbf{NE}$\downarrow$ & \textbf{OS}$\uparrow$ & \textbf{SR}$\uparrow$ & \textbf{SPL}$\uparrow$ & \textbf{NE}$\downarrow$ & \textbf{SR}$\uparrow$ & \textbf{SPL}$\uparrow$ & \textbf{nDTW}$\uparrow$ \\
        \midrule
        \multicolumn{13}{l}{\textit{Monocular methods (single-camera input)}} \\
        NaVid~\citep{zhang2024navid} & $\checkmark$ &  &  &  & 5.47 & 49.1 & 37.4 & 35.9 & -- & -- & -- & -- \\
        Uni-NaVid~\citep{zhang2024uni} & $\checkmark$ &  &  &  & 5.58 & 53.3 & 47.0 & 42.7 & 6.24 & 48.7 & 40.9 & -- \\
        StreamVLN~\citep{wei2025streamvln} & $\checkmark$ &  &  &  & 4.98 & 64.2 & 56.9 & 51.9 & 6.22 & 52.9 & 46.0 & -- \\
        CorrectNav~\citep{yu2025correctnav} & $\checkmark$ &  &  &  & 4.24 & 67.5 & 65.1 & 62.3 & 4.09 & 69.3 & 63.3 & \underline{75.2} \\
        DualVLN~\citep{wei2025dualvln} & $\checkmark$ &  &  &  & 4.05 & 70.7 & 64.3 & 58.5 & 4.58 & 61.4 & 51.8 & 70.0 \\
        Qwen-VLA~\citep{wang2026qwenvla} & $\checkmark$ &  &  &  & 5.10 & 69.0 & 57.3 & 51.2 & 5.80 & 59.6 & 47.8 & -- \\
        Qwen-RobotNav-4B~\citep{zhang2026qwenrobotnav} & $\checkmark$ &  &  &  & 4.22 & 73.6 & 66.9 & 60.5 & 4.15 & 71.3 & 61.5 & 68.6 \\
        Qwen-RobotNav-8B~\citep{zhang2026qwenrobotnav} & $\checkmark$ &  &  &  & 4.36 & 72.7 & 65.7 & 59.6 & 4.16 & 73.4 & 63.5 & 69.9 \\
        JanusVLN~\citep{zeng2026janusvln} & $\checkmark$ &  &  &  & 4.78 & 65.2 & 60.5 & 56.8 & 6.06 & 56.2 & 47.5 & 62.1 \\
        MapDream~\citep{lian2026mapdream} & $\checkmark$ &  &  &  & 4.59 & 64.4 & 59.8 & 54.4 & 4.96 & 59.4 & 49.2 & -- \\
        AwareVLN~\citep{guo2026awarevln} & $\checkmark$ &  &  &  & 4.02 & 73.5 & 65.4 & 55.1 & 3.95 & 67.6 & 56.1 & 65.7 \\
        AgentVLN-3B~\citep{xin2026agentvln} & $\checkmark$ &  & $\checkmark$ &  & 3.88 & 73.5 & 67.2 & 64.7 & 3.92 & 69.5 & 61.3 & 74.6 \\
        LightNav-0~\citep{wang2026lightnav} & $\checkmark$ &  &  &  & 3.91 & 73.7 & 68.5 & 62.8 & 3.66 & 73.6 & 64.5 & 67.4 \\
        SimpleVLN-4B~\citep{hong2026simplevln} & $\checkmark$ &  &  &  & \textbf{2.79} & \textbf{80.1} & \textbf{76.3} & \textbf{72.3} & \textbf{2.61} & 79.2 & 69.7 & \textbf{80.3} \\
        \midrule
        \multicolumn{13}{l}{\textit{\ours: Qwen3.5-4B (monocular)}} \\
        \rowcolor{gray!20}
        \ours (SFT) & $\checkmark$ &  &  &  & 3.91 & 73.0 & 68.0 & 62.9 & 3.61 & 74.1 & 64.3 & 68.6 \\
        \rowcolor{gray!20}
        \ours (SFT+RL) & $\checkmark$ &  &  &  & 3.13 & \underline{79.9} & 75.8 & 69.7 & 2.76 & \underline{82.1} & \textbf{71.5} & 73.8 \\
        \rowcolor{gray!20}
        \ours (SFT+MOPD) & $\checkmark$ &  &  &  & \underline{3.12} & \textbf{80.1} & \underline{76.0} & \underline{70.0} & \underline{2.66} & \textbf{82.2} & \underline{70.8} & 73.3 \\
        \midrule
        \multicolumn{13}{l}{\textit{Multi-view methods (panoramic or multi-camera input)}} \\
        ETPNav~\citep{an2024etpnav} &  & $\checkmark$ & $\checkmark$ & $\checkmark$ & 4.71 & 65.0 & 57.0 & 49.0 & 5.64 & 54.7 & 44.8 & -- \\
        HNR~\citep{wang2024lookahead} &  & $\checkmark$ & $\checkmark$ & $\checkmark$ & 4.42 & 67.0 & 61.0 & 51.0 & 5.50 & 56.3 & 46.7 & -- \\
        NavFoM~\citep{zhang2025embodied} &  & $\checkmark$ &  &  & 4.61 & 72.1 & 61.7 & 55.3 & 4.74 & 64.4 & 56.2 & 65.8 \\
        NavForesee~\citep{liu2025navforesee} &  & $\checkmark$ &  &  & 3.94 & 78.4 & 66.2 & 59.7 & 4.20 & 66.3 & 53.2 & -- \\
        SPAN-Nav~\citep{liu2026spannav} &  & $\checkmark$ &  &  & 4.07 & 75.3 & 66.3 & 59.3 & 4.20 & 69.7 & 60.1 & 67.9 \\
        ABot-N0~\citep{chu2026abotn0} &  & $\checkmark$ &  &  & 3.80 & 70.8 & 66.4 & 63.9 & 3.83 & 69.3 & 60.0 & -- \\
        Qwen-RobotNav-4B~\citep{zhang2026qwenrobotnav} &  & $\checkmark$ &  &  & 3.80 & 77.2 & 69.5 & 63.6 & 3.80 & 75.2 & 65.0 & 71.9 \\
        Qwen-RobotNav-8B~\citep{zhang2026qwenrobotnav} &  & $\checkmark$ &  &  & 3.53 & 78.5 & 72.1 & 66.6 & 3.58 & 76.5 & 65.7 & 72.5 \\
        ABot-N1~\citep{gong2026abotn1} &  & $\checkmark$ &  &  & 3.91 & 71.7 & 68.3 & 66.6 & 3.43 & 70.9 & 61.4 & -- \\
        OmniNav~\citep{xue2026omninav} &  & $\checkmark$ &  &  & 3.74 & 74.6 & 69.5 & 66.1 & 3.77 & 73.6 & 62.0 & -- \\
        PanoVLN~\citep{wang2026panovln} &  & $\checkmark$ &  &  & 2.83 & 83.1 & 77.3 & 70.6 & 2.85 & 78.0 & 65.9 & 73.3 \\
        \midrule
        \multicolumn{13}{l}{\textit{\ours: Qwen3.5-4B (panoramic)}} \\
        \rowcolor{gray!20}
        \ours (SFT) &  & $\checkmark$ &  &  & 3.27 & 77.3 & 73.6 & 69.5 & 3.22 & 78.1 & 69.0 & 73.7 \\
        \rowcolor{gray!20}
        \ours (SFT+RL) &  & $\checkmark$ &  &  & \textbf{2.79} & \underline{83.4} & \underline{78.7} & \underline{73.3} & \underline{2.39} & \underline{84.4} & \underline{73.7} & \textbf{75.9} \\
        \rowcolor{gray!20}
        \ours (SFT+MOPD) &  & $\checkmark$ &  &  & \underline{2.82} & \textbf{83.5} & \textbf{79.5} & \textbf{74.4} & \textbf{2.30} & \textbf{85.3} & \textbf{74.0} & \underline{75.7} \\
        \bottomrule
    \end{tabular}
\end{table*}

%% file: table/objectnav.tex
\begin{table}[t]
    \centering
    \footnotesize
    \setlength{\tabcolsep}{2.9pt}
    \caption{\textbf{Performance on object goal navigation.} MP3D~\citep{chang2017matterport3d} and HM3D v1/v2~\citep{ramakrishnan2021hm3d,batra2020objectnav}. SFT+RL is the ObjectNav specialist, and the other conventions follow Tab.~\ref{tab:vln-ce}.}
    \label{tab:objectnav}
    \begin{tabular}{lcccccc}
        \toprule
        \multirow{2}{*}{\textbf{Method}} & \multicolumn{2}{c}{\textbf{MP3D}} & \multicolumn{2}{c}{\textbf{HM3D v1}} & \multicolumn{2}{c}{\textbf{HM3D v2}} \\
        \cmidrule(lr){2-3} \cmidrule(lr){4-5} \cmidrule(lr){6-7}
        & \textbf{SR}$\uparrow$ & \textbf{SPL}$\uparrow$ & \textbf{SR}$\uparrow$ & \textbf{SPL}$\uparrow$ & \textbf{SR}$\uparrow$ & \textbf{SPL}$\uparrow$ \\
        \midrule
        \multicolumn{7}{l}{\textit{Monocular methods (single-camera input)}} \\
        VLFM~\citep{yokoyama2024vlfm} & 36.4 & 17.5 & 52.5 & 30.4 & 63.6 & 32.5 \\
        FiLM-Nav~\citep{yokoyama2025film} & -- & -- & 61.7 & 37.3 & 77.0 & 41.3 \\
        CogNav~\citep{cao2024cognav} & 46.6 & 16.1 & 72.5 & 26.2 & -- & -- \\
        Uni-NaVid~\citep{zhang2024uni} & -- & -- & 73.7 & 37.1 & -- & -- \\
        ApexNav~\citep{zhang2025apexnav} & 39.2 & 17.8 & 59.6 & 33.0 & 76.2 & 38.0 \\
        CompassNav~\citep{li2026compassnav} & 42.0 & 17.5 & 56.6 & 27.6 & 61.6 & 27.8 \\
        STRIVE~\citep{zhu2026strive} & 52.3 & 23.1 & 62.9 & 34.2 & 79.6 & 38.7 \\
        SysNav~\citep{zhu2026sysnav} & 50.7 & 18.1 & 63.7 & 30.5 & 80.8 & 37.2 \\
        OpenFrontier~\citep{padilla2026openfrontier} & 40.7 & 17.8 & -- & -- & 77.3 & 35.6 \\
        VLingNav~\citep{wang2026vlingnav} & \underline{58.9} & 26.5 & \underline{79.1} & 42.9 & \textbf{83.0} & 40.5 \\
        LightNav-0~\citep{wang2026lightnav} & 53.3 & 21.2 & 74.5 & 43.9 & 77.2 & 41.5 \\
        \midrule
        \multicolumn{7}{l}{\textit{\ours: Qwen3.5-4B (monocular)}} \\
        \rowcolor{gray!20}
        \ours (SFT) & 52.8 & 26.3 & 77.8 & 46.2 & 79.9 & \underline{41.8} \\
        \rowcolor{gray!20}
        \ours (SFT+RL) & \textbf{62.2} & \underline{27.8} & \textbf{79.5} & \textbf{47.6} & 81.8 & 41.1 \\
        \rowcolor{gray!20}
        \ours (SFT+MOPD) & \textbf{62.2} & \textbf{27.9} & 78.7 & \underline{47.4} & \underline{82.3} & \textbf{42.0} \\
        \midrule
        \multicolumn{7}{l}{\textit{Multi-view methods (panoramic or multi-camera input)}} \\
        WMNav~\citep{nie2025wmnav} & 45.4 & 17.2 & 58.1 & 31.2 & -- & -- \\
        Qwen-RobotNav-4B~\citep{zhang2026qwenrobotnav} & 52.2 & 16.0 & -- & -- & 75.6 & 30.6 \\
        Qwen-RobotNav-8B~\citep{zhang2026qwenrobotnav} & 48.8 & 17.7 & -- & -- & 71.2 & 33.0 \\
        \midrule
        \multicolumn{7}{l}{\textit{\ours: Qwen3.5-4B (panoramic)}} \\
        \rowcolor{gray!20}
        \ours (SFT) & 47.2 & 26.6 & 78.3 & 50.5 & 80.1 & \underline{45.0} \\
        \rowcolor{gray!20}
        \ours (SFT+RL) & \textbf{67.1} & \underline{28.1} & \textbf{80.7} & \underline{50.8} & \textbf{83.9} & 44.3 \\
        \rowcolor{gray!20}
        \ours (SFT+MOPD) & \underline{65.8} & \textbf{28.9} & \underline{80.1} & \textbf{51.6} & \underline{83.8} & \textbf{45.6} \\
        \bottomrule
    \end{tabular}
\end{table}

%% file: table/hm3d_ovon.tex
\begin{table}[t]
    \centering
    \footnotesize
    \setlength{\tabcolsep}{2.4pt}
    \caption{\textbf{Performance on open-vocabulary object navigation.} HM3D-OVON~\citep{yokoyama2024hm3d} seen-category, synonyms, and unseen-category splits. SFT+RL is the ObjectNav specialist, and the other conventions follow Tab.~\ref{tab:vln-ce}.}
    \label{tab:hm3d-ovon}
    \begin{tabular}{lcccccc}
        \toprule
        \multirow{2}{*}{\textbf{Method}} & \multicolumn{2}{c}{\textbf{Seen}} & \multicolumn{2}{c}{\textbf{Synonyms}} & \multicolumn{2}{c}{\textbf{Unseen}} \\
        \cmidrule(lr){2-3} \cmidrule(lr){4-5} \cmidrule(lr){6-7}
        & \textbf{SR}$\uparrow$ & \textbf{SPL}$\uparrow$ & \textbf{SR}$\uparrow$ & \textbf{SPL}$\uparrow$ & \textbf{SR}$\uparrow$ & \textbf{SPL}$\uparrow$ \\
        \midrule
        \multicolumn{7}{l}{\textit{Monocular methods (single-camera input)}} \\
        NavFoM~\citep{zhang2025embodied} & 37.7 & 25.5 & 43.3 & 29.9 & 43.6 & \textbf{31.3} \\
        VLFM~\citep{yokoyama2024vlfm} & 35.2 & 18.6 & 32.4 & 17.3 & 35.2 & 19.6 \\
        DAgRL+OD~\citep{yokoyama2024hm3d} & 38.5 & 21.1 & 39.0 & 21.4 & 37.1 & 19.8 \\
        MTU3D~\citep{zhu2025mtu} & 55.0 & 23.6 & 45.0 & 14.7 & 40.8 & 12.1 \\
        Uni-NaVid~\citep{zhang2024uni} & 41.3 & 21.1 & 43.9 & 21.8 & 39.5 & 19.8 \\
        OVSegDT~\citep{zemskova2025ovsegdt} & 43.6 & 20.1 & 40.1 & 17.9 & 44.7 & 20.6 \\
        CompassNav~\citep{li2026compassnav} & -- & -- & -- & -- & 43.5 & 21.6 \\
        SysNav~\citep{zhu2026sysnav} & -- & -- & -- & -- & \underline{54.9} & 26.1 \\
        OpenFrontier~\citep{padilla2026openfrontier} & -- & -- & -- & -- & 39.0 & 20.1 \\
        VLingNav~\citep{wang2026vlingnav} & 59.3 & 29.7 & \underline{56.8} & 30.1 & 50.1 & 24.6 \\
        LightNav-0~\citep{wang2026lightnav} & 55.3 & 31.2 & 54.6 & 29.6 & 47.0 & 24.2 \\
        \midrule
        \multicolumn{7}{l}{\textit{\ours: Qwen3.5-4B (monocular)}} \\
        \rowcolor{gray!20}
        \ours (SFT) & 53.4 & 31.8 & 52.2 & 31.7 & 44.2 & 26.0 \\
        \rowcolor{gray!20}
        \ours (SFT+RL) & \underline{60.1} & \underline{34.7} & \textbf{61.3} & \underline{33.7} & \textbf{55.4} & \underline{30.2} \\
        \rowcolor{gray!20}
        \ours (SFT+MOPD) & \textbf{60.3} & \textbf{35.3} & \textbf{61.3} & \textbf{34.0} & 53.8 & 29.6 \\
        \midrule
        \multicolumn{7}{l}{\textit{Multi-view methods (panoramic or multi-camera input)}} \\
        Qwen-RobotNav-4B~\citep{zhang2026qwenrobotnav} & 57.7 & 24.4 & 60.1 & 25.1 & 53.1 & 20.9 \\
        Qwen-RobotNav-8B~\citep{zhang2026qwenrobotnav} & 56.1 & 28.5 & 57.8 & 28.8 & 51.2 & 24.0 \\
        ABot-N0~\citep{chu2026abotn0} & 55.3 & 32.1 & 55.4 & 33.2 & 54.0 & 30.5 \\
        NavFoM (4 views)~\citep{zhang2025embodied} & 40.1 & 27.1 & 45.4 & 32.6 & 45.2 & 31.9 \\
        \midrule
        \multicolumn{7}{l}{\textit{\ours: Qwen3.5-4B (panoramic)}} \\
        \rowcolor{gray!20}
        \ours (SFT) & 45.3 & 32.5 & 42.6 & 31.5 & 33.9 & 25.0 \\
        \rowcolor{gray!20}
        \ours (SFT+RL) & \textbf{63.8} & \underline{38.0} & \underline{63.7} & \underline{37.3} & \textbf{58.9} & \underline{34.4} \\
        \rowcolor{gray!20}
        \ours (SFT+MOPD) & \underline{63.0} & \textbf{38.9} & \textbf{65.3} & \textbf{37.8} & \underline{58.0} & \textbf{34.8} \\
        \bottomrule
    \end{tabular}
\end{table}

%% file: table/evt_bench.tex
\begin{table}[t]
    \centering
    \footnotesize
    \setlength{\tabcolsep}{2.9pt}
    \caption{\textbf{Performance on embodied visual tracking.} STT and DT settings of EVT-Bench~\citep{wang2025trackvla}. SFT+RL is the tracking specialist, and the other conventions follow Tab.~\ref{tab:vln-ce}.}
    \label{tab:evt-bench}
    \begin{tabular}{lcccccc}
        \toprule
        \multirow{2}{*}{\textbf{Method}} & \multicolumn{3}{c}{\textbf{STT}} & \multicolumn{3}{c}{\textbf{DT}} \\
        \cmidrule(lr){2-4} \cmidrule(lr){5-7}
        & \textbf{SR}$\uparrow$ & \textbf{TR}$\uparrow$ & \textbf{CR}$\downarrow$ & \textbf{SR}$\uparrow$ & \textbf{TR}$\uparrow$ & \textbf{CR}$\downarrow$ \\
        \midrule
        \multicolumn{7}{l}{\textit{Monocular methods (single-camera input)}} \\
        TrackVLA++~\citep{liu2025trackvla++} & 86.0 & 81.0 & 2.10 & 66.5 & 68.8 & 4.71 \\
        NavFoM~\citep{zhang2025embodied} & 85.0 & 80.5 & -- & 61.4 & 68.2 & -- \\
        Qwen-RobotNav-4B~\citep{zhang2026qwenrobotnav} & 77.4 & 90.0 & 6.40 & -- & -- & -- \\
        Qwen-RobotNav-8B~\citep{zhang2026qwenrobotnav} & 78.6 & 89.7 & 5.70 & -- & -- & -- \\
        ABot-N0~\citep{chu2026abotn0} & 86.9 & 87.6 & 8.54 & 66.7 & 75.4 & 11.60 \\
        TrackVLA~\citep{wang2025trackvla} & 85.1 & 78.6 & 1.65 & 57.6 & 63.2 & 5.80 \\
        VLingNav~\citep{wang2026vlingnav} & 88.4 & 81.2 & 2.07 & 67.6 & 73.5 & 5.51 \\
        ReferTrack~\citep{ye2026refertrack} & 89.4 & \textbf{92.5} & \textbf{1.60} & 73.3 & \underline{81.8} & 7.60 \\
        LightNav-0~\citep{wang2026lightnav} & \underline{91.7} & 87.7 & 1.87 & \underline{82.6} & 80.1 & 4.62 \\
        DobotTrack~\citep{deng2026dobottrack} & 90.2 & \underline{92.3} & 3.60 & 72.5 & \textbf{83.3} & 8.30 \\
        \midrule
        \multicolumn{7}{l}{\textit{\ours: Qwen3.5-4B (monocular)}} \\
        \rowcolor{gray!20}
        \ours (SFT) & 82.8 & 78.0 & 4.48 & 67.6 & 71.1 & 6.98 \\
        \rowcolor{gray!20}
        \ours (SFT+RL) & \textbf{91.8} & 85.9 & 1.71 & \textbf{84.2} & 80.9 & \textbf{2.78} \\
        \rowcolor{gray!20}
        \ours (SFT+MOPD) & 90.6 & 85.1 & \underline{1.64} & 81.7 & 80.0 & \underline{2.99} \\
        \midrule
        \multicolumn{7}{l}{\textit{Multi-view methods (panoramic or multi-camera input)}} \\
        TrackVLA++ (4 views)~\citep{liu2025trackvla++} & \underline{90.9} & 82.7 & \textbf{1.50} & \underline{74.0} & 73.7 & \textbf{3.51} \\
        NavFoM (4 views)~\citep{zhang2025embodied} & 88.4 & 80.7 & -- & 62.0 & 67.9 & -- \\
        ABot-N1~\citep{gong2026abotn1} & 90.1 & \textbf{89.8} & 4.27 & 67.4 & \textbf{84.4} & 17.90 \\
        \midrule
        \multicolumn{7}{l}{\textit{\ours: Qwen3.5-4B (panoramic)}} \\
        \rowcolor{gray!20}
        \ours (SFT) & 84.4 & 80.0 & 2.70 & 69.2 & 72.2 & 6.69 \\
        \rowcolor{gray!20}
        \ours (SFT+RL) & \textbf{91.2} & \underline{87.0} & 1.78 & \textbf{82.1} & 82.1 & 4.56 \\
        \rowcolor{gray!20}
        \ours (SFT+MOPD) & \textbf{91.2} & \underline{87.0} & \underline{1.57} & \textbf{82.1} & \underline{82.2} & \underline{4.34} \\
        \bottomrule
    \end{tabular}
\end{table}

%% file: table/mopd_all_settings.tex
\begin{table*}[t]
    \centering
    \footnotesize
    \setlength{\tabcolsep}{5pt}
    \caption{\textbf{SR of the teachers and the MOPD students on all ten benchmarks with the panoramic camera.} The first row gives the three 4B RL teachers at their reported checkpoints, each on the benchmarks of its task family (Tabs.~\ref{tab:vln-ce}--\ref{tab:evt-bench}), so it is not a single policy. Each of the other rows is one student at the step marked in Fig.~\ref{fig:qwen35-mopd-pano}. Bold denotes the best result in each column.}
    \label{tab:mopd-all}
    \begin{tabular}{lcccccccccc}
        \toprule
        \multirow{2}{*}{\textbf{Policy}} & \multicolumn{2}{c}{\textbf{VLN-CE}} & \multicolumn{3}{c}{\textbf{ObjectNav}} & \multicolumn{3}{c}{\textbf{HM3D-OVON}} & \multicolumn{2}{c}{\textbf{EVT-Bench}} \\
        \cmidrule(lr){2-3} \cmidrule(lr){4-6} \cmidrule(lr){7-9} \cmidrule(lr){10-11}
        & \textbf{R2R} & \textbf{RxR} & \textbf{MP3D} & \textbf{HM3D v1} & \textbf{HM3D v2} & \textbf{Seen} & \textbf{Synonyms} & \textbf{Unseen} & \textbf{STT} & \textbf{DT} \\
        \midrule
        4B RL teachers & 78.7 & 84.4 & \textbf{67.1} & 80.7 & \textbf{83.9} & \textbf{63.8} & 63.7 & \textbf{58.9} & \textbf{91.2} & \textbf{82.1} \\
        \midrule
        4B MOPD student & \textbf{79.5} & \textbf{85.3} & 65.8 & 80.1 & 83.8 & 63.0 & \textbf{65.3} & 58.0 & \textbf{91.2} & \textbf{82.1} \\
        2B MOPD student & 78.2 & 81.8 & 64.7 & \textbf{81.2} & 82.5 & 62.5 & 63.1 & 53.7 & 90.5 & 79.0 \\
        0.8B MOPD student & 74.0 & 77.1 & 60.7 & 78.8 & 80.1 & 60.8 & 61.1 & 46.9 & 90.2 & 73.5 \\
        \bottomrule
    \end{tabular}
\end{table*}

%% file: table/ablation_scheme.tex
\begin{table}[t]
    \centering
    \footnotesize
    \setlength{\tabcolsep}{4pt}
    \caption{\textbf{Ablation of the post-training scheme.} SR with the panoramic camera, and its mean over the three benchmarks. Multi-task RL is reported at the step with its highest mean SR, and the MOPD students are those of Fig.~\ref{fig:qwen35-mopd-pano}. Bold denotes the best result of each size.}
    \label{tab:ablation-scheme}
    \begin{tabular}{clcccc}
        \toprule
        \textbf{Params} & \textbf{Policy} & \textbf{R2R} & \textbf{MP3D} & \textbf{DT} & \textbf{Mean} \\
        \midrule
        \multirow{7}{*}{4B}
        & SFT & 73.6 & 47.2 & 69.2 & 63.3 \\
        & Instruction-following specialist & 78.7 & 50.6 & 67.5 & 65.6 \\
        & ObjectNav specialist & 74.6 & \textbf{67.1} & 71.7 & 71.1 \\
        & Tracking specialist & 73.7 & 48.2 & \textbf{82.1} & 68.0 \\
        & Parameter averaging & 76.0 & 61.1 & 77.6 & 71.6 \\
        & Multi-task RL & 77.1 & 65.6 & 79.9 & 74.2 \\
        & \cellcolor{gray!20}MOPD student & \cellcolor{gray!20}\textbf{79.5} & \cellcolor{gray!20}65.8
        & \cellcolor{gray!20}\textbf{82.1} & \cellcolor{gray!20}\textbf{75.8} \\
        \midrule
        \multirow{3}{*}{2B}
        & SFT & 73.5 & 49.2 & 58.5 & 60.4 \\
        & Multi-task RL & 77.4 & 61.4 & \textbf{80.0} & 72.9 \\
        & \cellcolor{gray!20}MOPD student & \cellcolor{gray!20}\textbf{78.2} & \cellcolor{gray!20}\textbf{64.7}
        & \cellcolor{gray!20}79.0 & \cellcolor{gray!20}\textbf{74.0} \\
        \midrule
        \multirow{3}{*}{0.8B}
        & SFT & 65.6 & 43.0 & 64.5 & 57.7 \\
        & Multi-task RL & 73.9 & 58.8 & 66.2 & 66.3 \\
        & \cellcolor{gray!20}MOPD student & \cellcolor{gray!20}\textbf{74.0} & \cellcolor{gray!20}\textbf{60.7}
        & \cellcolor{gray!20}\textbf{73.5} & \cellcolor{gray!20}\textbf{69.4} \\
        \bottomrule
    \end{tabular}
\end{table}

%% file: table/ablation_rl.tex
\begin{table}[t]
    \centering
    \footnotesize
    \setlength{\tabcolsep}{5pt}
    \caption{\textbf{Ablation of the RL design.} SR with the panoramic camera. Ours is the ObjectNav specialist. Each variant changes one component of online RL and otherwise uses the settings of the specialist.}
    \label{tab:ablation-rl}
    \begin{tabular}{lcc}
        \toprule
        \textbf{Variant} & \textbf{MP3D} & \textbf{OVON unseen} \\
        \midrule
        \rowcolor{gray!20}
        Ours & \textbf{67.1} & \textbf{58.9} \\
        \midrule
        \multicolumn{3}{l}{\textit{Selection of training decisions}} \\
        All decisions & 64.6 & 58.6 \\
        \midrule
        \multicolumn{3}{l}{\textit{Sampling and advantage}} \\
        Without discarding all-success groups & 61.5 & 55.1 \\
        Without the floor $\sigma_{\min}$ & 63.9 & 57.1 \\
        \midrule
        \multicolumn{3}{l}{\textit{Reward}} \\
        Binary success reward & 64.5 & 54.6 \\
        \midrule
        \multicolumn{3}{l}{\textit{Training scenes}} \\
        One half of the scenes & 65.1 & 57.6 \\
        One eighth of the scenes & 61.0 & 56.4 \\
        \bottomrule
    \end{tabular}
\end{table}

%% file: table/ablation_backbone.tex
\begin{table*}[t]
    \centering
    \footnotesize
    \setlength{\tabcolsep}{2.3pt}
    \caption{\textbf{Qwen3.5 and Qwen3-VL implementations.} Both rows are 4B students distilled from the three RL specialists of their implementation and evaluated with a monocular camera. Bold denotes the better result in each column.}
    \label{tab:ablation-backbone}
    \begin{tabular}{l*{20}{c}}
        \toprule
        \multirow{3}{*}{\textbf{Backbone}} & \multicolumn{4}{c}{\textbf{VLN-CE}} & \multicolumn{6}{c}{\textbf{ObjectNav}} & \multicolumn{6}{c}{\textbf{HM3D-OVON}} & \multicolumn{4}{c}{\textbf{EVT-Bench}} \\
        \cmidrule(lr){2-5} \cmidrule(lr){6-11} \cmidrule(lr){12-17} \cmidrule(lr){18-21}
        & \multicolumn{2}{c}{\textbf{R2R}} & \multicolumn{2}{c}{\textbf{RxR}} & \multicolumn{2}{c}{\textbf{MP3D}} & \multicolumn{2}{c}{\textbf{HM3D v1}} & \multicolumn{2}{c}{\textbf{HM3D v2}} & \multicolumn{2}{c}{\textbf{Seen}} & \multicolumn{2}{c}{\textbf{Synonyms}} & \multicolumn{2}{c}{\textbf{Unseen}} & \multicolumn{2}{c}{\textbf{STT}} & \multicolumn{2}{c}{\textbf{DT}} \\
        & \textbf{SR}$\uparrow$ & \textbf{nDTW}$\uparrow$ & \textbf{SR}$\uparrow$ & \textbf{nDTW}$\uparrow$ & \textbf{SR}$\uparrow$ & \textbf{SPL}$\uparrow$ & \textbf{SR}$\uparrow$ & \textbf{SPL}$\uparrow$ & \textbf{SR}$\uparrow$ & \textbf{SPL}$\uparrow$ & \textbf{SR}$\uparrow$ & \textbf{SPL}$\uparrow$ & \textbf{SR}$\uparrow$ & \textbf{SPL}$\uparrow$ & \textbf{SR}$\uparrow$ & \textbf{SPL}$\uparrow$ & \textbf{SR}$\uparrow$ & \textbf{CR}$\downarrow$ & \textbf{SR}$\uparrow$ & \textbf{CR}$\downarrow$ \\
        \midrule
        Qwen3-VL-4B & 73.7 & 66.4 & 78.2 & 70.1 & 57.4 & 23.9 & 77.4 & 46.3 & 81.0 & \textbf{44.3} & 55.6 & 31.5 & 53.5 & 30.1 & 47.8 & 24.9 & \textbf{91.9} & 1.92 & \textbf{84.9} & 3.20 \\
        \rowcolor{gray!20}
        Qwen3.5-4B (ours) & \textbf{76.0} & \textbf{67.0} & \textbf{82.2} & \textbf{73.3} & \textbf{62.2} & \textbf{27.9} & \textbf{78.7} & \textbf{47.4} & \textbf{82.3} & 42.0 & \textbf{60.3} & \textbf{35.3} & \textbf{61.3} & \textbf{34.0} & \textbf{53.8} & \textbf{29.6} & 90.6 & \textbf{1.64} & 81.7 & \textbf{2.99} \\
        \bottomrule
    \end{tabular}
\end{table*}

%% file: table/real_latency.tex
\begin{table}[t]
    \centering
    \footnotesize
    \caption{\textbf{Latency on the Unitree Go2.} Mean time per frame over 80 frames of instruction following. The total is the sum of the rows. Other processing covers request and result handling, and on the server also JPEG decoding, history construction, and the other model stages.}
    \label{tab:real-latency}
    \begin{tabular}{llc}
        \toprule
        \multicolumn{2}{l}{\textbf{Stage}} & \textbf{Latency (ms)} \\
        \midrule
        \multirow{4}{*}{Client}
        & Image processing on the Jetson & 7.6 \\
        & Wait for the inference loop & 30.0 \\
        & Network transfer and dispatch & 64.6 \\
        & Other processing & 2.1 \\
        \midrule
        \multirow{5}{*}{Server}
        & Multimodal preprocessing & 9.9 \\
        & Vision encoding & 36.0 \\
        & Language-model prefill & 64.1 \\
        & Language-model decoding & 40.5 \\
        & Other processing & 14.8 \\
        \midrule
        \multicolumn{2}{l}{Total} & 269.6 \\
        \bottomrule
    \end{tabular}
\end{table}

%% file: section/conclusion.tex
\section{Conclusion}

In this paper, we presented \ours, a framework that learns a generalist navigation policy by decoupling task specialization from policy unification. Because multi-task RL shows negative transfer across instruction following, ObjectNav, and EVT, \ours trains one RL specialist per task family and unifies the three in a single student through multi-teacher on-policy distillation, in which each specialist supervises the trajectories that the student itself generates. Both stages rest on a token-based action representation whose exact log-probabilities give SFT, RL, and distillation a common action space. RL raises the SR of the SFT policy on all ten benchmarks with both cameras, by up to 25.0 points, and the 4B student keeps nearly all of this gain in one model. Over three representative benchmarks its mean SR is 75.8\%, against 63.3\% for the SFT policy and 76.0\% for the specialists, and it attains state-of-the-art success rates on eight of the ten public benchmarks with the panoramic camera. The 2B and 0.8B students gain 13.6 and 11.7 points in mean SR over their SFT policies, and at all three sizes the students exceed multi-task RL, by 1.6, 1.1, and 3.1 points. The same 4B student also carries out all three task families on two real robots, a quadruped and a humanoid.

\ours has several limitations that point to directions for future work. First, our multi-task RL baseline reuses the configurations of the specialists without joint tuning, and a jointly tuned baseline remains to be compared. Second, the policy receives no information about the body of the robot, which showed in the one real-robot failure, an arm of the humanoid hitting a wall corner, and conditioning the policy on the embodiment is a natural next step. Third, the model uses a single decision pathway and, on the robots, runs on a remote GPU server rather than on the onboard computer. A dual-system design could leave obstacle avoidance and frequent trajectory corrections to a small reactive policy, while a slower VLM planner reasons over long horizons. Finally, all navigation training data are collected in simulation, and pretraining on Internet-scale video could cover more open-world concepts and add scenes and motion patterns that curated embodied datasets rarely contain.

%% file: section/appendix.tex
\appendix[Implementation Details]
\label{app:impl}

\subsection{Supervised Fine-Tuning}
\label{app:qwen35-sft}
SFT uses AdamW with exponential decay rates of $(\beta_1,\beta_2)=(0.9,0.95)$ for the first- and second-moment estimates of the gradient, a learning rate of $1.5\times10^{-5}$ with a warmup over $1\%$ of the steps and cosine decay toward $10^{-7}$, a weight decay of $0.05$, and gradient clipping at $1.0$. A batch holds 128 packed sequences of $8{,}192$ tokens, about $1.05$M tokens. Training runs on a server with 16 NVIDIA H100 GPUs and takes 22 hours.

\subsection{Online RL}
\label{app:qwen35}\label{app:qwen35-pano}
Each RL run uses one node with 8 NVIDIA RTX PRO 5000 Blackwell GPUs, shared in alternating phases by 32 instances of the Habitat simulator~\citep{savva2019habitat}, one vLLM engine per GPU~\citep{kwon2023efficient}, and a fully sharded data parallel (FSDP) trainer. Each episode is pinned to one engine, which caches its visual tokens. The language model is trained with AdamW at a constant learning rate of $10^{-6}$, with $(\beta_1,\beta_2)=(0.9,0.999)$, a weight decay of $0.01$, and gradient clipping at $1.0$.

\subsection{Multi-Teacher Distillation}
\label{app:qwen35-mopd}
Each MOPD update draws 128 instances with one rollout each and retains at most 32 decisions per episode with the event-based selector of Sec.~\ref{sec:rl-selection}. The loss is the Huber-clipped $\mathrm{K}_2$ of Eq.~\eqref{eq:opd-loss} with $c=3$, optimized at a learning rate of $10^{-6}$ on one node of 8 GPUs.